# Double Conditioning Architecture: A Hybrid Neural Approach for Refining Multi-Horizon Demand Forecasts

Adolfo González[a]* and Víctor Parada[a]

[a] Department of Computer Engineering and Informatics, Faculty of Engineering, University of Santiago of Chile, Santiago, Chile

* Corresponding author. Email: adolfo.gonzalez.c@usach.cl

ORCID
Adolfo González: https://orcid.org/0009-0008-4452-1285
Víctor Parada: https://orcid.org/0000-0002-8649-5694

E-MAIL
Adolfo González: adolfo.gonzalez.c@usach.cl
Víctor Parada: victor.parada@usach.cl

**Abstract**

Multi-horizon demand forecasting presents challenges related to temporal accuracy and cumulative demand volume estimation, even when forecasts are already available. This study proposes Double Conditioning Architecture (DCA), a hybrid and modular neural architecture designed to refine existing forecasts through double conditioning, volumetric adjustment, and deviation control relative to an external predictive signal. The evaluation involved nine heterogeneous datasets, three temporal partitions, and a twelve-period forecasting horizon, considering three neural configurations: DNN-LSTM-DCA, TCN-Transformer-DCA, and TSMixer-TimeXer-DCA. The initial predictive signal was obtained using Overall Weighted Average (OWA) selection. Performance was assessed using Global Relative Accuracy (GRA), an indicator of agreement between cumulative forecasted and observed demand volumes, together with WAPE and sMAPE. The results showed consolidated descriptive improvements in GRA and statistically significant aggregate reductions in WAPE and sMAPE, although performance varied across demand characteristics. These findings support the potential of DCA as an extensible architecture for refining multi-horizon forecasts. Its design allows predictive signals generated by different forecasting methods to be incorporated through conditioned neural mechanisms and controlled volumetric corrections.

# 1. Introduction

Demand forecasting is an essential component of purchasing, inventory, production, and supply planning, as it enables organizations to anticipate the resources required to maintain operational continuity and control associated costs. In particular, forecasting demand over multiple future periods provides information for determining procurement and replenishment volumes while balancing product availability against inventory costs. Deviations between forecasted and observed demand can lead to excess inventory, tied-up capital, stockouts, and reduced service levels, making forecasting accuracy both a statistical and an operational concern (Fildes et al., 2025; Makridakis et al., 2022).

These challenges become more pronounced in multi-horizon forecasting, where increasing uncertainty, error propagation, and dependencies between future periods can affect both the temporal distribution and the cumulative volume of forecasted demand (Ben Taieb et al., 2012; Cerqueira et al., 2024; Taieb & Atiya, 2016). Consequently, a forecast trajectory may exhibit deviations that affect planned procurement or replenishment quantities, even when its accuracy at individual horizons remains competitive. Evaluating such forecasts therefore requires consideration of both horizon-specific errors and their effects on the aggregate estimates used in operational planning (Strøm & Gundersen, 2024; Svetunkov et al., 2024).

In practical applications, forecasts may originate from individual models, model selection procedures, forecast combinations, or expert judgment. However, none of these approaches guarantees that the estimated future demand volume will closely approximate actual demand. Previous research has investigated forecast combination strategies, hybrid learning methods, and the correction of previously generated predictions (Meisenbacher et al., 2022; Smyl, 2020; X. Wang et al., 2023; Zhang et al., 2023). Although these approaches offer opportunities for improvement, forecast adjustments do not consistently produce favorable results and may affect individual future periods and total forecasted volume differently (Fildes et al., 2025; Yeon et al., 2026). This motivates the investigation of mechanisms capable of refining an entire forecast trajectory while accounting for its temporal and volumetric characteristics.

To address this problem, Double Conditioning Architecture (DCA) is proposed as a hybrid neural architecture for refining multi-horizon forecasts using an external predictive guide. The proposed architecture integrates two sequential neural blocks, each associated with a conditioning mechanism, a volumetric adjustment layer that complements both conditioning mechanisms, and a final filter that restricts deviations from the original predictive guide. Its design accommodates external forecasts generated by individual models, selection procedures, forecast combinations, or expert judgment. Historical time-series information and endogenous variables are incorporated to learn corrections aimed at improving future demand estimates in terms of both their temporal distribution and cumulative volume over the forecasting horizon.

The study hypothesizes that integrating double neural conditioning with guided volumetric adjustment can improve multi-horizon forecasting accuracy and reduce deviations between cumulative forecasted demand and actual demand through learned corrections constrained relative to the initial predictive guide. To examine this hypothesis, the architecture is evaluated over a twelve-period forecasting horizon under different training scenarios and demand characteristics.

## 2. Literature Review

Demand forecasting accuracy has direct implications for operational planning, as estimated future demand provides a basis for procurement, replenishment, and inventory allocation decisions. Forecasting deviations can lead to discrepancies between planned resources and actual requirements, affecting costs and service levels (Fildes et al., 2025; Makridakis et al., 2022). These challenges intensify in multi-horizon forecasting, where uncertainty, error propagation, and temporal dependencies complicate the estimation of future demand trajectories (Ben Taieb et al., 2012; Cerqueira et al., 2024; Taieb & Atiya, 2016). Furthermore, multi-horizon optimization and evaluation must account for properties that may be obscured when forecasting errors are aggregated into a single measure (Strøm & Gundersen, 2024; Svetunkov et al., 2024). In this context, forecast refinement is relevant for its potential to reduce statistical errors and produce volume estimates more closely aligned with future operational requirements.

Multi-horizon forecasting presents additional difficulties compared with single-period prediction due to the trade-offs involving bias, variance, and temporal dependence associated with recursive, direct, and multiple-output strategies (Ben Taieb et al., 2012; Taieb & Atiya, 2016). Empirical evidence indicates that forecasting accuracy may deteriorate as the prediction horizon increases, even when competitive methods are employed (Cerqueira et al., 2024; Makridakis et al., 2022). Moreover, estimation based on multi-step errors may exhibit different properties from learning procedures designed for a single horizon, reinforcing the need to consider the predictive behavior of the entire forecast trajectory (Svetunkov et al., 2024).

Neural and hybrid architectures have been employed to address these difficulties by integrating complementary learning mechanisms. Smyl (2020) combines exponential smoothing with recurrent neural networks, whereas Lim et al. (2021) incorporate attention mechanisms, variable selection, and historical and future information within a multi-horizon architecture. Meisenbacher et al. (2022) identify several components of automated forecasting processes, including optimization, model selection, and forecast combination. These studies provide a basis for developing architectures that integrate different neural transformations and information sources within a unified forecasting process.

Another research direction investigates model selection and forecast combination to reduce reliance on a single prediction. Meta-learning methods relate historical time-series characteristics to the expected performance of different models, whereas forecast combination approaches use weighting schemes to exploit information from multiple predictions (Montero-Manso et al., n.d.; Talagala et al., 2022). Forecast combination can also mitigate certain sources of uncertainty associated with data, parameters, and models (X. Wang et al., 2023). In neural forecasting, Kourentzes et al. (2014) demonstrate that the operators used to combine neural network ensemble forecasts influence the resulting accuracy and robustness. Nevertheless, the outputs of these procedures remain estimates that may deviate from actual future demand.

Reusing forecasts through subsequent learning mechanisms represents an alternative approach to addressing these limitations. Zhang et al. (2023) propose a multi-horizon model that incorporates corrections to predictions generated by recurrent networks, while Cerqueira et al. (2024) develop a procedure that uses forecast trajectories and historical observations to address dependencies between horizons in multi-step forecasting. Similarly, Mouatadid et al. (2023) demonstrate that adaptive correction using machine learning can improve previously generated operational forecasts. These studies indicate that an initial forecast trajectory can serve as input to additional learning processes rather than necessarily being treated as the final system output.

Recent studies have also proposed residual mechanisms that operate on existing forecasts. Yeon et al. (2026) develop a correction module that combines information from the initial trajectory with residual components and differentiated weights across forecast horizon segments. However, applying adjustments does not necessarily guarantee improvements in accuracy. Fildes et al. (2025) examine the value added by interventions in demand forecasting, emphasizing the need to evaluate their effects on predictive accuracy. These findings motivate further investigation into mechanisms capable of learning adaptive corrections while controlling their effects on the original forecast trajectory.

Evaluating forecast refinement presents another challenge in multi-horizon settings. Aggregating forecasting errors into a single measure may conceal performance differences across periods, time series, and temporal conditions, limiting the interpretation of the improvements obtained (Strøm & Gundersen, 2024). Moreover, results may vary depending on the objective function and forecasting horizon, requiring estimation and evaluation procedures to remain consistent with the multi-step prediction problem (Svetunkov et al., 2024; Taieb & Atiya, 2016). Consequently, evaluating the refinement of a future forecast trajectory requires examining both temporal accuracy and the agreement between cumulative forecasted and observed demand volumes.

Building on these foundations, Double Conditioning Architecture (DCA) is proposed as a hybrid neural architecture that integrates two sequential neural blocks with guided conditioning mechanisms, a volumetric adjustment layer, and a final deviation filter referenced to the original forecast trajectory. Unlike approaches that apply corrections exclusively to the final output, DCA incorporates information from the predictive guide during neural processing through two conditioning stages, complemented by a volumetric mechanism that operates on the conditioned predictions. The final filter subsequently restricts deviations from the initial guide. The study investigates whether this integration can improve multi-horizon forecasting performance and cumulative volume accuracy, establishing a connection between neural forecast refinement and operational planning requirements.

## 3. Materials and Methods

### 3.1. Double Conditioning Architecture (DCA)

Double Conditioning Architecture (DCA) is a hybrid neural architecture designed to refine multi-horizon demand forecasts through double neural conditioning, volumetric adjustment, and deviation control relative to an external predictive guide. Its purpose is to learn corrections to a previously generated forecast trajectory, considering both the temporal distribution of demand and the cumulative volume estimated over the future forecasting horizon.

DCA integrates two sequentially connected conditioned neural blocks (BNC1 and BNC2), a volumetric adjustment layer, and a final deviation filter, as illustrated in Figure 1. Each block incorporates a neural transformation and a conditioning mechanism that uses the external forecast trajectory during processing. The architecture builds on principles of conditioned neural learning and multi-horizon forecast correction (Lim et al., 2021; Zhang et al., 2023), integrated into the refinement framework proposed in this study.

The formulation considers a forecasting horizon $H$, defined as the number of future periods to be predicted. The neural blocks are represented by general functions without specifying a particular neural architecture, allowing different configurations to be subsequently evaluated during the experimental phase.

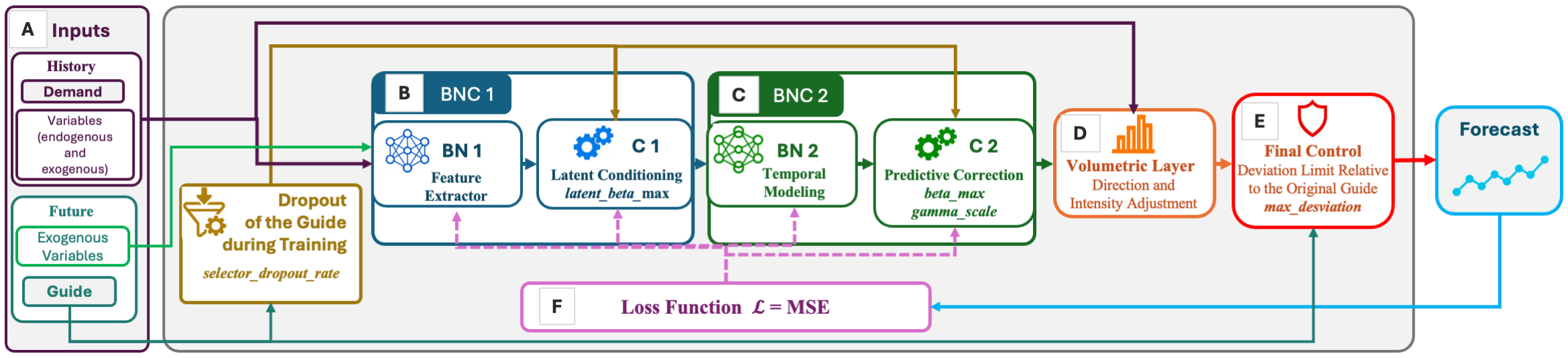

**Figure 1.** Double Conditioning Architecture (DCA).

## A. Architecture Inputs

DCA receives historical information, complementary variables, and an external forecast trajectory referred to as the predictive guide. The input sequence consists of $T$ historical observations, comprising endogenous variables and, when available, exogenous variables:

$$\mathrm{X}_t = \{\mathrm{x}_1, \mathrm{x}_2, \ldots, \mathrm{x}_T\} \tag{1}$$

The external predictive guide is represented as:

$$\mathrm{G}_t = [g_{t+1}, g_{t+2}, \ldots, g_{t+H}] \tag{2}$$

where $g_{t+h}$ denotes the initial forecast for horizon $h$. The guide may originate from an individual forecasting model, a model selection procedure, a forecast combination, or expert judgment. The architecture imposes no restrictions on the method used to generate this reference, provided that it is aligned with the forecasting horizon. When future exogenous variables are available, they are represented as:

$$\mathrm{E}_t = [\mathrm{e}_{t+1}, \ldots, \mathrm{e}_{t+H}] \tag{3}$$

The historical input and available future exogenous variables provide the context used by the neural blocks, while the predictive guide is incorporated into the conditioning mechanisms and retained in its original form as the reference for the final deviation control.

## B. First Conditioned Neural Block (BNC 1)

The first block consists of a generic neural transformation, denoted as BN1, and a latent conditioning mechanism, C1. The neural transformation processes the historical sequence and generates an internal representation:

$$\mathrm{Z}_1 = f_{\theta_1}(\mathrm{X}_t) \tag{4}$$

where $f_{\theta_1}$ represents the neural function of the first block, $\theta_1$ denotes its trainable parameters, and $\mathrm{Z}_1$ is the resulting latent representation. The C1 conditioner incorporates information from the predictive guide into this representation. To this end, the available guide is normalized and projected into a space compatible with the neural representation:

$$\mathrm{Q}_1 = \phi_{\omega_1}\left(\mathrm{Z}_1, \widetilde{\mathrm{G}}_t, \mathrm{M}\right) \tag{5}$$

where $\widetilde{\mathrm{G}}_t$ denotes the normalized guide, $\mathrm{M}$ represents the guide availability mask, and $\phi_{\omega_1}$ is a trainable neural transformation. The latent correction is computed as:

$$\Delta \mathrm{Z}_1 = \texttt{latent_beta_max} \cdot \max(|\mathrm{Z}_1|, 1) \odot \tanh(\mathrm{Q}_1) \tag{6}$$

where $\odot$ denotes element-wise multiplication, and operations on $\mathrm{Z}_1$ are applied component-wise. The conditioned representation is defined as:

$$\mathrm{Z}_1^C = \mathrm{Z}_1 + \mathbb{I}_{\mathrm{G}} \Delta \mathrm{Z}_1 \tag{7}$$

where $\mathbb{I}_{\mathrm{G}}$ indicates the availability of valid guide information. The hyperparameter latent_beta_max controls the maximum relative magnitude of the adjustment applied to latent activations without directly modifying the forecasted demand quantities. C1 enables the internal representations generated by BN1 to be modified using the external forecast trajectory. The resulting conditioned representation serves as the input to the second neural block.

## C. Second Conditioned Neural Block (BNC 2)

The second block integrates a generic neural transformation, BN2, and a predictive correction mechanism, C2. The neural function receives the conditioned representation from the first block:

$$\mathrm{Z}_2 = f_{\theta_2}(\mathrm{Z}_1^C) \tag{8}$$

where $f_{\theta_2}$ represents the second neural transformation and $\theta_2$ denotes its trainable parameters. From this representation, a base forecast is generated for the $H$ future periods:

$$\widehat{\mathrm{Y}}^{base} = p_{\theta_p}(\mathrm{Z}_2) \tag{9}$$

The C2 conditioner uses the resulting representation, the base forecast, and the external predictive guide to compute a learned residual correction. The conditioning intensity is expressed as:

$$\beta_2 = \texttt{beta_max} \cdot \sigma\left(f_\beta\left(\mathrm{Z}_2, \widehat{\mathrm{Y}}^{base}, \mathrm{G}_t, \mathrm{E}_t\right)\right) \tag{10}$$

where $\sigma$ is the sigmoid function and $f_\beta$ represents a trainable transformation. The residual correction is computed as:

$$\mathrm{R}_2 = \texttt{gamma_scale} \cdot f_r\left(\mathrm{Z}_2, \hat{\mathrm{Y}}^{base}, \mathrm{G}_t, \mathrm{E}_t\right) \tag{11}$$

The conditioned correction is then obtained as:

$$\Delta_2 = \beta_2 \odot \mathrm{R}_2 \tag{12}$$

Thus, beta_max limits the intensity of the predictive conditioning mechanism, whereas gamma_scale regulates the scale of the learned residual correction. To constrain the intermediate adjustment, a horizon-specific limit is defined according to the magnitude of the predictive guide:

$$L_h = \texttt{max_deviation} \cdot \max(|g_{t+h}|, 1) \tag{13}$$

The correction is constrained as follows:

$$\Delta_{2,h}^{*} = \mathrm{clip}\left(\Delta_{2,h}, -L_h, L_h\right) \tag{14}$$

When the predictive guide is available, the forecast conditioned by C2 is expressed as:

$$\hat{y}_{t+h}^{C2} = g_{t+h} + \Delta_{2,h}^{*} \tag{15}$$

When the guide is unavailable during processing, the base forecast generated by the second block is retained. This mechanism enables the predictive correction to be learned by jointly considering the neural representation and the external reference. The use of previously generated forecasts to produce additional corrections has precedents in the studies by Zhang et al. (2023) and Yeon et al. (2026).

## D. Volumetric Adjustment Layer

Following the second conditioned neural block, DCA incorporates a volumetric adjustment layer that complements forecast trajectory refinement by adjusting its direction and intensity. Its conceptual foundation derives from approaches addressing demand magnitude in irregular time series, particularly studies on lumpy and intermittent demand (Gutierrez et al., 2008; Rožanec et al., 2022). In DCA, this principle is adapted to refine an entire forecast trajectory without separating the forecasting process into independent models for demand occurrence and magnitude. The layer uses the forecast generated by C2, the original predictive guide, the base forecast, and the available neural representations, incorporating relevant historical information to learn an adjustment direction shared across the forecasting horizon and a period-specific adjustment intensity. The global direction is defined as:

$$d_v = \tanh\left(f_d(\mathrm{U}_v)\right), \qquad -1 < d_v < 1 \tag{16}$$

where $\mathrm{U}_v$ represents the information used by the volumetric adjustment layer, and $f_d$ is a trainable transformation. The intensity for each forecasting horizon is obtained as:

$$a_{v,h} = \sigma\left(f_{a,h}(\mathrm{U}_v)\right), \qquad 0 < a_{v,h} < 1 \tag{17}$$

The combination of these components is defined as:

$$s_{v,h} = d_v \cdot a_{v,h} \tag{18}$$

The direction $d_v$ is shared across all forecasting horizons, whereas $a_{v,h}$ regulates the correction intensity for each period. To preserve the original reference, the deviation introduced by C2 is first considered:

$$\delta_{2,h} = \text{clip}(\hat{y}_{t+h}^{C2} - g_{t+h}, -L_h, L_h) \tag{19}$$

The remaining margin available for volumetric correction is determined according to the adjustment direction:

$$m_h = \begin{cases} \max\left(0, L_h - \delta_{2,h}\right), & s_{v,h} \geq 0 \\ \max\left(0, L_h + \delta_{2,h}\right), & s_{v,h} < 0 \end{cases} \tag{20}$$

The volumetric correction is then computed as:

$$\delta_{v,h} = \text{clip}\left(\delta_{2,h} + s_{v,h} m_h, -L_h, L_h\right) \tag{21}$$

Finally, the forecast adjusted by the volumetric layer is expressed as:

$$\hat{y}_{t+h}^{V} = g_{t+h} + \delta_{v,h} \tag{22}$$

This formulation allows the volumetric layer to learn the direction and intensity of additional adjustments using the remaining margin relative to the original predictive guide, without accumulating an additional percentage-based deviation limit after C2. The volumetric adjustment layer remains active as a fixed component of the DCA configuration evaluated in this study.

### E. Final Deviation Filter Relative to the Predictive Guide

The final DCA mechanism consists of a filter that restricts deviations of the refined forecasts from the original forecast trajectory. This control is applied only once, after neural and volumetric processing, to the predictions transformed back to the original demand scale. Let:

$$\rho = \texttt{max_deviation} \tag{23}$$

where $\rho$ represents the maximum permitted deviation proportion. When the predictive guide is positive, the allowable interval is defined as:

$$L_h^{final} = g_{t+h}(1 - \rho) \tag{24}$$

$$U_h^{final} = g_{t+h}(1 + \rho) \tag{25}$$

The final forecast for each horizon is obtained as:

$$\hat{y}_{t+h} = \begin{cases} \text{clip}\left(\hat{y}_{t+h}^{V}, g_{t+h}(1 - \rho), g_{t+h}(1 + \rho)\right), & g_{t+h} > 0 \\ g_{t+h}, & g_{t+h} \leq 0 \end{cases} \tag{26}$$

Thus, for positive guide values, the final prediction remains within the permitted interval, whereas zero or negative values are preserved according to the established policy. The final filter neither modifies the internal transformations of the neural blocks nor replaces the learning performed by the conditioning mechanisms. Its function is to impose a deterministic constraint on the resulting forecast trajectory, using the original predictive guide at each horizon as the reference.

## F. Training and Loss Function

DCA is trained through error backpropagation to update the parameters of the neural blocks, conditioning mechanisms, and volumetric adjustment layer. Let $\Theta$ denote the set of trainable parameters:

$$\Theta = \{\theta_1, \theta_2, \theta_p, \omega_1, \omega_2, \omega_v\} \tag{27}$$

The general optimization objective is expressed as:

$$\Theta^{*} = \underset{\Theta}{\operatorname{argmin}} \mathcal{L}\left(\mathrm{Y}, \widehat{\mathrm{Y}}(\Theta)\right) \tag{28}$$

where $\mathrm{Y}$ represents the observed values and $\widehat{\mathrm{Y}}$ denotes the forecasts generated by DCA. The loss function used during training is specified by the loss_function parameter. For mean squared error (MSE), the expression is defined as:

$$\mathcal{L}_{\mathrm{MSE}} = \frac{1}{NH} \sum_{i=1}^{N} \sum_{h=1}^{H} \left(y_{i,t+h} - \hat{y}_{i,t+h}\right)^2 \tag{29}$$

where $N$ denotes the number of samples and $H$ represents the forecasting horizon. Additionally, DCA incorporates a dropout mechanism that controls the availability of the predictive guide during training, based on the dropout regularization principle (Srivastava et al., 2014). The effective availability mask is expressed as:

$$M_h^{train} = M_h \cdot B_h \tag{30}$$

where:

$$B_h \sim \mathrm{Bernoulli}(1 - \texttt{selector_dropout_rate}) \tag{31}$$

The hyperparameter selector_dropout_rate determines the probability of temporarily masking the predictive guide at each forecasting horizon during training. This mechanism allows the neural blocks to learn to generate estimates when the external reference is unavailable. During inference, this dropout is disabled, and the original predictive guide remains available to the conditioning mechanisms. Regardless of this mechanism, the final deviation filter uses the unmodified original guide as its reference for enforcing the deviation limit.

## G. Hyperparameters of the DCA Architecture

The hyperparameters presented in Table 1 regulate the behavior of the conditioning, adjustment, and control mechanisms without determining the specific neural architecture used in BN1 and BN2.

**Table 1.** Hyperparameters used in DCA.

| HYPERPARAMETER | MECHANISM | DATA TYPE | ADMISSIBLE RANGE | FUNCTION |
| --- | --- | --- | --- | --- |
| latent_beta_max | C1, following BN | Real (float) | [0, 1] | Regulates the relative magnitude of the latent correction. |
| beta_max | C2, following BN2 | Real (float) | [0, 1] | Limits the intensity of predictive conditioning. |
| gamma_scale | C2, following BN2 | Real (float) | $(0, +\infty)$ | Controls the scale of the residual correction. |
| selector_dropout_rate | Conditioning during training | Real (float) | [0, 1) | Regulates the probability of masking the predictive guide during training. |
| max_deviation | C2, volumetric adjustment layer, and final deviation filter | Real (float) | [0, 1] | Establishes the correction limits and the maximum permitted final deviation. |
| loss_function | Neural training | Categorical (string) | mse | Defines the loss function used during training. |
| epochs | Neural training | Integer (int) | ≥ 1 | Determines the number of training epochs. |

Overall, DCA can be expressed as a composition of transformations:

$$\widehat{\mathrm{Y}} = \mathcal{F}_{\rho} \circ \mathcal{V} \circ \mathcal{C}_2 \circ \mathcal{N}_2 \circ \mathcal{C}_1 \circ \mathcal{N}_1(\mathrm{X}_t, \mathrm{E}_t, \mathrm{G}_t) \tag{32}$$

where $\mathcal{N}_1$ and $\mathcal{N}_2$ represent the generic neural blocks, $\mathcal{C}_1$ and $\mathcal{C}_2$ denote their conditioning mechanisms, $\mathcal{V}$ represents the volumetric adjustment layer, and $\mathcal{F}_{\rho}$ denotes the final deviation filter.

### H. General DCA Algorithm

**Algorithm 1.** Double Conditioning Architecture (DCA) Inference

```
Input:
  X: historical sequence
  E: future exogenous variables, if available
  G: external predictive signal for H forecasting horizons
  Θ: trained neural parameters
  ρ: maximum permitted deviation

1. Z1 ← BN1(X)
2. Z1c ← C1(Z1, G)
3. Z2 ← BN2(Z1c)
4. Ybase ← Predictive_projection(Z2)
5. Yc ← C2(Z2, Ybase, G, E)
6. Yv ← Volumetric_layer(Yc, Ybase, G, Z1c, Z2, X)
7. Yv ← Inverse_transformation(Yv)
8. For h = 1, ..., H:
     If G[h] > 0:
       Yfinal[h] ← clip(Yv[h], G[h] × (1 - ρ), G[h] × (1 + ρ))
     Otherwise:
       Yfinal[h] ← G[h]

Output:
  Yfinal: refined forecast trajectory
```

## 3.2. Neural Architectures for DCA

DCA allows different neural networks to be incorporated into its two processing blocks. The first block (BN1) considers Deep Neural Network (DNN), Temporal Convolutional Network (TCN), and Time-Series Mixer (TSMixer), whereas the second block (BN2) employs Long Short-Term Memory (LSTM), Transformer, and TimeXer. This configuration enables different combinations to be evaluated without modifying the conditioning mechanisms or the overall DCA structure.

### 3.2.1. First Neural Block (BN1)

DNN: A deep neural network that uses dense layers to learn nonlinear representations of the data. In DCA, it is implemented through dense transformations applied to the input sequence while preserving its temporal structure (Goodfellow et al., 2016).

TCN: An architecture that uses dilated temporal convolutions and residual connections to extract patterns and dependencies from sequential data (Bai et al., 2018).

TSMixer: An architecture based on multilayer perceptrons (MLPs) that combines information through temporal and feature-mixing operations, using residual connections and normalization (S.-A. Chen et al., 2023).

**Algorithm 2.** Processing of the First Neural Block (BN1)

---

**Input:**

```
  X: historical sequence
  A1: neural architecture (DNN, TCN, or TSMixer)
  Θ1: neural parameters of BN1

1. If A1 = DNN:
  Z1 ← Dense_transformations(X, Θ1)

2. If A1 = TCN:
  Z1 ← Dilated_temporal_convolutions(X, Θ1)
  Z1 ← Residual_connections(Z1)

3. If A1 = TSMixer:
  Z1 ← Temporal_mixing_MLP(X, Θ1)
  Z1 ← Feature_mixing_MLP(Z1)
  Z1 ← Normalization_and_residuals(Z1)
```

**Output:**

```
  Z1: latent representation for conditioner C1
```

### 3.2.2. Second Neural Block (BN2)

LSTM: A recurrent neural network that uses memory mechanisms and gates to learn short- and long-term temporal dependencies (Hochreiter & Schmidhuber, 1997).

Transformer: An architecture based on multi-head self-attention mechanisms that model dependencies across different temporal positions, using dense transformations, normalization, and residual connections (Vaswani et al., 2017).

TimeXer: A Transformer-based architecture that incorporates exogenous variables through attention mechanisms. DCA employs an adaptation that integrates temporal patches, a global token, and attention mechanisms to process endogenous and exogenous information (Y. Wang et al., 2024).

The architectures described above serve as interchangeable neural components within DCA. Their specific combinations and configurations are established subsequently in the experimental design.

**Algorithm 3.** Processing of the Second Neural Block (BN2)

---

**Input:**

```
  Z1c: conditioned representation from C1
  A2: neural architecture (LSTM, Transformer, or TimeXer)
  Θ2: neural parameters of BN2

1. If A2 = LSTM:
  Z2 ← LSTM_recurrent_processing(Z1c, Θ2)

2. If A2 = Transformer:
  Z2 ← Representation_projection(Z1c)
  Z2 ← Multihead_self_attention(Z2, Θ2)
  Z2 ← Transformations_and_residuals(Z2)

3. If A2 = TimeXer:
  Z2 ← Temporal_segmentation(Z1c)
  Z2 ← Global_token_incorporation(Z2)
```

```
  Z2 ← TimeXer_attention(Z2, Θ2)
```

**Output:**

```
  Z2: temporal representation for predictive projection and conditioner C2
```

### 3.2.3. Implemented Neural Combinations

The neural architectures integrated into DCA were implemented using PyTorch, with a shared 64-dimensional latent representation that connects the BN1 and BN2 blocks to the conditioning mechanisms. BN1 primarily focuses on extracting and transforming features from the historical sequence, whereas BN2 models temporal dependencies and provides the representation used to generate the base multi-horizon forecast.

Table 2 presents the implemented configurations, specifying the layers, dimensions, operations, and internal parameters of each architecture. These parameters correspond to the characteristics of the neural networks and are distinct from the hyperparameters governing the DCA conditioning mechanisms.

**Table 2.** Configuration of the neural architectures implemented in BN1 and BN2.

| BLOCK | ARCHITECTURE | DESCRIPTION AND CONFIGURATION |
| --- | --- | --- |
| **BN1** | DNN | Deep neural network based on nonlinear dense transformations (Goodfellow et al., 2016). Four dense layers with 128, 64, 32, and 64 neurons were implemented, using ReLU activation and a dropout rate of 0.20 after the first two layers. Processing is performed at each time step, preserving the sequential structure and generating a 64-dimensional representation. |
| **BN1** | TCN | Temporal convolutional network using dilated convolutions and residual connections (Bai et al., 2018). Three blocks were implemented with 64 filters, a kernel size of 3, and dilation rates of 1, 2, and 4. Each block incorporates two convolutions, ReLU activations, a dropout rate of 0.20, and a residual connection. The output preserves the temporal dimension and contains 64 features. |
| **BN1** | TSMixer | Architecture based on multilayer perceptrons for temporal and feature mixing (S.-A. Chen et al., 2023). An initial projection to 64 dimensions was implemented, followed by two TSMixer blocks. Each block uses a linear transformation along the temporal axis and an MLP structure with 64, 128, and 64 neurons for feature mixing, incorporating LayerNorm, residual connections, and a dropout rate of 0.20. |
| **BN2** | LSTM | Recurrent architecture based on memory states and gating mechanisms for representing temporal dependencies (Hochreiter & Schmidhuber, 1997). An LSTM layer with 64 hidden units and a 64-dimensional input was implemented. The final hidden state constitutes the temporal representation used for predictive projection. |
| **BN2** | Transformer | Architecture based on self-attention mechanisms (Vaswani et al., 2017). A 64-dimensional projection and a Transformer block with two attention heads, a key dimension of 64 per head, and a feed-forward network with 128 hidden units were implemented. The block incorporates residual connections, LayerNorm, and a dropout rate of 0.10 in its branches. The temporal representation is obtained through average pooling. |
| **BN2** | TimeXer | Adaptation of TimeXer for temporal processing with exogenous information (Y. Wang et al., 2024). Temporal patches with a maximum length of 8, a 64-dimensional projection, positional encodings, and a trainable global token were implemented. The architecture includes self-attention and cross-attention with four heads, a dropout rate of 0.10, and a feed-forward network with dimensions of 64, 128, and 64, using GELU activation. Historical information and future exogenous variables are incorporated through specific projections and cross-attention. |

The three BN1 alternatives generate 64-dimensional representations, which are subsequently processed by the C1 latent conditioner. Similarly, BN2 receives the conditioned representation and generates a 64-dimensional temporal representation. In TimeXer, the model's historical variables and future exogenous variables are additionally incorporated through the attention mechanisms described above.

For all three configurations, the temporal output of BN2 is processed through two dense layers with 64 and 32 neurons, respectively, using ReLU activation, followed by a linear projection that generates the base forecast for the H future horizons. This representation subsequently feeds the C2 predictive conditioner and the volumetric adjustment layer.

The DCA-specific hyperparameters operate on the conditioning and refinement mechanisms independently of the selected neural architectures. Table 1 summarizes their relationship with the blocks and optimization conditions. The internal parameters of BN1 and BN2 define the structure of each network, whereas the DCA hyperparameters regulate correction intensity and training conditions. Variable hyperparameter optimization was performed using Optuna, with HEF (González & Parada, 2026) as the external objective function and identical search spaces across all experimental configurations. Neural training employed the Adam optimizer.

### 3.3. Backtesting Strategy

For each demand series, the final observations are reserved as an out-of-sample evaluation segment, while the preceding observations are used for model estimation. The forecasting horizon is defined according to the temporal frequency of each series, maintaining consistency with the corresponding time unit.

A fixed-origin, multi-step forecasting strategy is employed, in which models are estimated exclusively using observations preceding the evaluation segment and subsequently generate forecasts for the reserved periods. These forecasts are compared with the observed values to calculate out-of-sample performance metrics. This procedure preserves chronological order and prevents the use of future information during training, consistent with the temporal evaluation practices described by Tashman (2000) and Hyndman and Koehler (2006).

The partition configurations, forecasting horizon, and their application to the datasets are specified subsequently in the experimental design.

### 3.4. Predictive Performance Evaluation Metrics

Predictive performance is evaluated ex post, in conjunction with the previously defined temporal backtesting strategy, by comparing the generated forecasts with the actual observations reserved for out-of-sample evaluation. Global Relative Accuracy (GRA) is considered an indicator of volumetric coherence, complemented by Weighted Absolute Percentage Error (WAPE) and symmetric Mean Absolute Percentage Error (sMAPE). These metrics allow different properties of the forecasts to be examined, recognizing that error measures are not necessarily equivalent or interchangeable (Gneiting, 2011; Hyndman & Koehler, 2006). WAPE expresses the cumulative absolute error relative to the total observed volume:

$$\text{WAPE} = \frac{\sum_{t=1}^{T} |y_t - \hat{y}_t|}{\sum_{t=1}^{T} |y_t|} \times 100 \tag{33}$$

This measure evaluates the aggregate relative error over the forecasting horizon, with lower values indicating better performance. Its calculation requires a nonzero denominator. Cases with zero cumulative observed demand over the forecasting horizon are excluded from the WAPE evaluation. In turn, sMAPE represents the average symmetric percentage error:

$$\text{sMAPE} = \frac{100}{T} \sum_{t=1}^{T} \frac{2|y_t - \hat{y}_t|}{|y_t| + |\hat{y}_t|}$$

(34)

Lower values indicate greater accuracy. Interpretation requires caution when observed and forecasted values are zero or close to zero (Hyndman & Koehler, 2006; Kolassa, 2020). When both observed and forecasted values are zero, the corresponding error term is set to zero, reflecting exact agreement between observed and forecasted demand for that period.

From an operational perspective, a demand forecast represents the expected volume over a given horizon. Although multi-horizon forecasts can be evaluated individually, the difference between total forecasted and observed volumes is also relevant for procurement, replenishment, and inventory planning. For this reason, Global Relative Accuracy (GRA) is used as a normalized indicator of coherence between the total forecasted volume and the observed volume over the evaluation horizon:

$$\text{GRA} = 1 - \frac{\left|\sum_{t=1}^{T} \hat{y}_t - \sum_{t=1}^{T} y_t\right|}{\max\left(\sum_{t=1}^{T} y_t, \varepsilon\right)} \tag{35}$$

where $y_t$ represents observed demand, $\hat{y}_t$ denotes the forecast, T is the number of evaluated periods, and $\varepsilon = 1$ is used to prevent numerical instability. Cases with zero cumulative observed demand are excluded from this evaluation. Values close to 1 indicate greater agreement between cumulative volumes, whereas negative values may occur when the absolute difference exceeds the observed volume. GRA allows both the cumulative trajectory at each forecasting horizon and the final volumetric outcome to be evaluated. This measure is used as a specific indicator of volumetric coherence and does not replace period-by-period accuracy metrics or directly incorporate inventory costs, stockouts, or operational constraints. Its application complements predictive evaluation while maintaining the distinction between individual forecasting errors and cumulative demand differences (Gneiting, 2011; Kolassa, 2020).

### 3.5. Overall Weighted Average Selection Criterion

To generate an initial forecast trajectory that can serve as an input guide to DCA, the Overall Weighted Average (OWA) criterion is considered. This criterion was employed in the M4 competition to compare the relative performance of forecasting models against the Naïve2 benchmark method (Makridakis et al., 2018; Makridakis & Petropoulos, 2020). OWA combines the sMAPE and MASE metrics, normalized by the errors obtained from the benchmark method. For each candidate model m, OWA is defined as:

$$\text{OWA}_m = \frac{1}{2}\left(\frac{\text{sMAPE}_m}{\text{sMAPE}_b} + \frac{\text{MASE}_m}{\text{MASE}_b}\right) \tag{36}$$

where $\text{sMAPE}_\beta$ and $\text{MASE}_\beta$ represent the errors of the Naïve2 benchmark method. The selected model is determined as:

$$m^* = \underset{m \in \mathcal{M}}{\text{argmin}}\ \text{OWA}_m \tag{37}$$

where $\mathcal{M}$ denotes the set of candidate models. In this study, OWA is used exclusively as a procedure for generating one of the DCA inputs and does not constitute an internal component of the architecture. Model selection is performed using available historical information, without incorporating observations from the segment reserved for final evaluation.

Accordingly, DCA receives an initial forecast trajectory that is subsequently processed through its double conditioning, volumetric adjustment, and final deviation control mechanisms, while remaining independent of the procedure used to generate the predictive guide.

### 3.6. Structural Classification of Demand

To characterize time-series behavior and subsequently analyze the effectiveness of DCA under different demand patterns, the classification proposed by Syntetos et al. (2005) is employed. This classification considers the Average Demand Interval (ADI) between positive demand occurrences and the squared coefficient of variation ($CV^2$) of demand magnitudes. Using thresholds of $ADI = 1.32$ and $CV^2 = 0.49$, the time series are grouped into four categories: Smooth, Intermittent, Erratic, and Lumpy.

### 3.7. Experimental Design

The experimental design evaluates the ability of DCA to refine a forecast trajectory obtained through automatic model selection and improve its performance relative to the initial predictive guide. To this end, a common procedure is established for data preparation, backtesting, model optimization, OWA-based selection, DCA application, and predictive performance evaluation using GRA, WAPE, and sMAPE.

Figure 2 presents the complete experimental workflow, organized into ten stages: datasets, backtesting, training and test partitions, candidate models, optimization, evaluation using HEF, OWA-based selection, DCA application, predictive performance measurement, and results analysis.

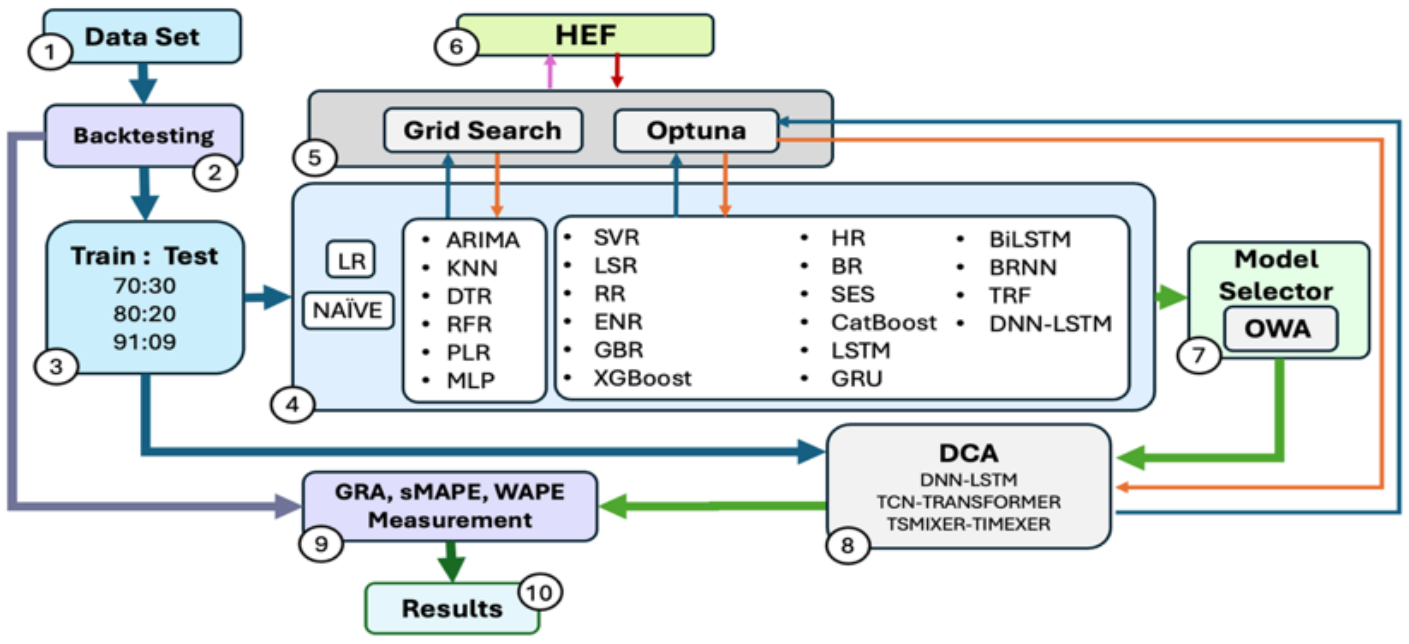

**Figure 2.** Experimental Framework.

**Stage 1: Datasets.** The experimental analysis uses nine datasets with different temporal frequencies, lengths, and demand structures: Walmart (Yasser, 2021), M5 (Makridakis et al., 2022), BRAF (de Haan, 2021a), M4 (Makridakis et al., 2018), Beer (Kilts Center for Marketing, n.d.), MAN (de Haan, 2021b), M3 (Makridakis & Hibon, 2000), Analgesics, and Cheeses (Kilts Center for Marketing, n.d.). Table 3 presents the time series and observations. Each series is characterized using the classification proposed by Syntetos et al. (2005), distinguishing Smooth, Intermittent, Erratic, and Lumpy demand patterns. This classification is used exclusively for the subsequent analysis of DCA performance according to demand characteristics.

**Table 3.** Datasets used in the experiments.

| DATASET | FREQUENCY | SERIES | OBSERVATIONS | SMOOTH | INTERMITTENT | ERRATIC | LUMPY |
| --- | --- | --- | --- | --- | --- | --- | --- |
| Walmart | Weekly | 45 | 4,680 | 45 | 0 | 0 | 0 |
| M5 | Daily | 643 | 231,480 | 60 | 489 | 15 | 79 |
| BRAF | Monthly | 586 | 28,128 | 0 | 373 | 0 | 213 |
| M4 | Weekly | 294 | 29,780 | 293 | 0 | 1 | 0 |
| Beer | Weekly | 648 | 76,464 | 47 | 392 | 45 | 164 |
| MAN | Weekly | 850 | 30,600 | 3 | 386 | 41 | 420 |
| M3 | Monthly | 1,428 | 51,408 | 1,414 | 0 | 14 | 0 |
| Analgesics | Weekly | 437 | 51,566 | 169 | 143 | 40 | 85 |
| Cheeses | Weekly | 402 | 47,436 | 172 | 97 | 73 | 60 |

**Stage 2: Backtesting.** A fixed-origin temporal backtesting strategy is employed, in which the final 12 periods of each demand series are reserved as an out-of-sample evaluation segment and excluded from training. The models are estimated exclusively using preceding observations and generate forecasts for the 12 reserved periods. These forecasts are subsequently compared with the actual values previously set aside to evaluate predictive performance, preserving chronological order and preventing future information leakage (Hyndman & Koehler, 2006; Tashman, 2000). The forecasting horizon is set to $H = 12$ periods, corresponding to days, weeks, or months, depending on the original frequency of each series.

**Stage 3: Training–Test Split.** Each dataset is evaluated using three temporal partition configurations: 91:9, 80:20, and 70:30, corresponding to the proportions of observations allocated to training and testing, respectively. These partitions are applied exclusively to the historical observations preceding the 12 periods reserved for final out-of-sample evaluation. These partitions allow the procedure's behavior to be analyzed under different levels of historical information availability, while preserving chronological order and the same multi-horizon evaluation protocol established in the preceding stage.

**Stage 4: Candidate Models.** The experimental framework comprises 24 forecasting models from different methodological families, including benchmark, statistical, machine learning, ensemble, and deep learning models. The models considered are Naïve, LR, ARIMA, KNN, DTR, RFR, PLR, MLP, SVR, LSR, RR, ENR, GBR, XGBoost, HR, BR, SES, CatBoost, LSTM, GRU, BiLSTM, BRNN, Transformer, and DNN-LSTM. This diversity enables the evaluation of different forecasting approaches, recognizing that their performance may vary according to time-series characteristics (Fildes & Petropoulos, 2015; Meisenbacher et al., 2022). The models are grouped according to their configuration strategy, distinguishing benchmark methods, exhaustive Grid Search, and automatic optimization using Optuna. Their characteristics are presented in Table 4.

**Table 4.** Candidate forecasting models.

| MODEL | CLUSTER | EXPLANATION |
|---|---|---|
| NAÏVE | - | Naïve forecasting is a simple benchmark method that uses the most recent observed value as the forecast for future periods. It provides a basic reference against which the performance of more sophisticated forecasting models can be evaluated (Makridakis & Hibon, 2000). |
| ARIMA | ES | Autoregressive Integrated Moving Average is a classical time series approach that captures linear relationships through autoregressive components, moving averages, and differencing to address trends. It is particularly effective for stationary data or for series that can be rendered stationary through appropriate transformations (Box et al., 2015). |
| KNN | ES | K-Nearest Neighbors is a nonparametric technique that estimates values based on the average of the k nearest neighbors in the feature space. It is characterized by its simplicity, interpretability, and its capacity to handle nonlinear data structures (Altman, 1992). |
| DTR | ES | Decision Tree Regression generates partitions through hierarchical decision rules, resulting in interpretable models, although they are prone to overfitting (Breiman et al., 2017). |
| RFR | ES | Random Forest Regressor constructs an ensemble of multiple decision trees trained on random subsets of the data, thereby improving predictive accuracy and reducing overfitting (Breiman, 2001). |
| PLR | ES | Polynomial Regression extends linear regression by incorporating polynomial terms, thereby enabling the modeling of nonlinear relationships in a straightforward manner (Montgomery et al., 2021). |
| MLP | ES | Multilayer Perceptron is an artificial neural network with one or more hidden layers, capable of capturing complex nonlinear relationships and widely used in regression and classification tasks (Haykin, 1994). |
| LR | - | Linear Regression is a fundamental regression model that estimates the relationship between independent and dependent variables by minimizing the squared error (Montgomery et al., 2021). |
| SVR | SCS | Support Vector Regression is an extension of support vector machines for regression tasks, designed to identify a function that lies within a specified tolerance margin from the observed values, employing kernel functions to capture complex relationships (Smola & Schölkopf, 2004). |
| LSR | SCS | Lasso Regression incorporates an L1 regularization penalty, thereby facilitating automatic variable selection by shrinking less relevant coefficients to zero (Tibshirani, 1996). |
| RR | SCS | Ridge Regression applies an L2 regularization penalty, which mitigates multicollinearity without eliminating variables (Hoerl & Kennard, 1970). |
| ENR | SCS | Elastic Net Regression combines L1 and L2 penalties, enabling the selection of relevant variables while controlling for collinearity (Zou & Hastie, 2005). |
| GBR | SCS | Gradient Boosting Regressor constructs decision trees sequentially, where each new tree corrects the errors of the preceding ones, achieving high predictive performance at the cost of increased calibration complexity (Friedman, 2001). |
| XGBoost | SCS | An optimized implementation of gradient boosting improves computational speed, regularization, and the handling of missing data, making it particularly effective for structured prediction problems (T. Chen & Guestrin, 2016). |
| HR | SCS | Huber Regressor is a robust regression technique that employs the Huber loss function, combining sensitivity to small squared errors with resistance to outliers (Huber, 1964). |
| BR | SCS | Bayesian Ridge Regression introduces prior distributions over the regression coefficients, thereby incorporating uncertainty into the parameter estimates (MacKay, 1992). |
| SES | SCS | Simple Exponential Smoothing is applied to time series without trend or seasonality, assigning greater weight to recent observations through an exponential decay rule (Brown, 1959). |
| CatBoost | SCS | A boosting algorithm that efficiently handles categorical variables without explicit encoding and reduces overfitting through ordered boosting (Prokhorenkova et al., 2018). |
| LSTM | SCS | Long Short-Term Memory is a recurrent architecture designed to capture long-term dependencies in sequential data, particularly useful in time series applications (Hochreiter & Schmidhuber, 1997). In the present study, a regression-oriented variant is implemented, consisting of two LSTM layers (with 128 and 64 units, respectively, and tanh activation), a dropout mechanism of 30%, an intermediate dense layer with 32 neurons (ReLU activation), and a linear output layer. The model is compiled using the Adam optimizer and employs mean squared error (MSE) as the loss function. |
| GRU | SCS | Gated Recurrent Unit is a recurrent architecture designed to model temporal dependencies through a simplified gating mechanism, reducing computational complexity compared to LSTM while maintaining an adequate capacity to represent sequential dynamics, which makes it particularly suitable for time series applications (Cho et al., 2014). In the present study, a regression-oriented variant is implemented, consisting of a single GRU layer with 64 units and tanh activation, followed by an intermediate dense layer with 64 neurons and ReLU activation. The output layer corresponds to a dense layer whose dimensionality is adjusted according to the prediction horizon under consideration, thereby enabling direct multi-step forecasting. The model is compiled using the Adam optimizer and employs mean squared error (MSE) as the loss function, ensuring consistency in predictive performance evaluation. |
| BiLSTM | SCS | Bidirectional Long Short-Term Memory Neural Network is a bidirectional recurrent architecture that extends the LSTM model by simultaneously processing the temporal sequence in both forward and backward directions, thereby enabling the capture of past and future dependencies within the observation window and improving the representation of complex temporal patterns (Graves & Schmidhuber, 2005; Schuster & Paliwal, 1997). In the present study, a multi-step regression-oriented variant is implemented, consisting of two stacked BiLSTM layers with 64 and 32 units, respectively. The first layer operates in full sequential mode, while the second condenses the temporal information into a final state representation. To mitigate the risk of overfitting, dropout regularization with a rate of 20% is applied after each recurrent layer. The resulting representation is subsequently processed through two intermediate dense layers with 64 and 32 neurons, respectively, both using ReLU activation, before applying a dense output layer with linear activation whose dimensionality is adjusted according to the prediction horizon under consideration, thereby enabling direct multi-step forecasting. The model is trained using the Adam optimizer and employs mean squared error (MSE) as the loss function, ensuring consistency in predictive performance evaluation. |
| BRNN | SCS | Bidirectional Simple Recurrent Neural Network is a bidirectional recurrent architecture based on simple recurrent units, which processes the input temporal sequence simultaneously in forward and backward directions, thereby capturing bidirectional temporal dependencies within the observation window, albeit with a simpler structure than LSTM or GRU variants (Schuster & Paliwal, 1997). In the present study, a multi-step regression-oriented variant is implemented, consisting of a single bidirectional SimpleRNN layer with 64 units and tanh activation, which condenses the temporal information into a final representative state. The resulting representation is subsequently processed through an intermediate dense layer with 64 neurons and ReLU activation, before applying a dense output layer whose dimensionality is adjusted according to the prediction horizon under consideration, thereby enabling direct multi-step forecasting. The model is trained using the Adam optimizer and |
| | | employs mean squared error (MSE) as the loss function, ensuring consistent evaluation of predictive performance. |
| TRF | SCS | Transformer Model for Time Series is an architecture based on autoregressive self-attention mechanisms that dispenses with explicit recurrence and enables the modeling of long-range temporal dependencies through multi-head attention, making it particularly suitable for capturing complex and non-local relationships in temporal sequences (Vaswani et al., 2017). In the present study, a multi-step regression-oriented variant is implemented, beginning with a dense projection of the input into a 64-dimensional representation space, followed by a Transformer block composed of a multi-head attention mechanism with two heads and an internal feed-forward network of 128 units. The block incorporates residual connections, layer normalization, and dropout regularization, allowing stable information propagation and robust learning of temporal dependencies. The resulting representation is subsequently transformed through flattening and two intermediate dense layers with 64 and 32 neurons, respectively, both using ReLU activation, before applying a dense output layer with linear activation whose dimensionality is adjusted according to the prediction horizon under consideration, thereby enabling direct multi-step forecasting. The model is trained using the Adam optimizer and employs mean squared error (MSE) as the loss function, ensuring consistency in predictive performance evaluation. |
| DNN-LSTM | SCS | Deep Neural Network–Long Short-Term Memory is a hybrid neural architecture that combines the temporal modeling capabilities of LSTM networks with fully connected deep layers for nonlinear feature transformation and regression. LSTM components are well suited to capturing long-term dependencies in sequential data (Hochreiter & Schmidhuber, 1997), while deep feedforward layers enhance the model’s capacity to learn complex nonlinear representations (Goodfellow et al., 2016). In the present study, the model consists of two stacked LSTM layers with 128 and 64 units and tanh activation, each followed by 30% dropout. The recurrent representation is subsequently processed by dense layers with 128, 64, and 32 neurons using ReLU activation, with additional 20% dropout after the first two dense layers. The output layer is adjusted to the forecasting horizon, enabling direct multi-step prediction. The model is trained using the Adam optimizer and mean squared error (MSE) as the loss function. |

**Stage 5: Model Optimization.** Two hyperparameter optimization strategies are employed. Grid Search is applied to models with discrete and bounded search spaces, exhaustively evaluating the predefined combinations. Optuna, in turn, is used to automatically explore broader and more flexible hyperparameter spaces (Akiba et al., 2019). For models optimized using Optuna, a fixed budget of 21 trials is established per optimization process, whereas Grid Search systematically evaluates all configurations included in each model's search space.

**Stage 6: Hierarchical Evaluation Function (HEF).** Candidate model optimization employs HEF as a common external objective function (González & Parada, 2026). HEF enables the evaluation and selection of model configurations from different methodological families using a shared performance criterion, facilitating the comparability of results. Its application is independent of each model's internal training mechanisms and provides the criterion used to guide hyperparameter optimization.

**Stage 7: OWA Based Selection.** Once the candidate models have been trained and optimized, the Overall Weighted Average (OWA) criterion, previously defined in Section 3.5, is applied to select the model with the best relative performance. The multi-horizon forecast trajectory generated by the selected model is used as an external predictive guide for DCA. Selection is performed exclusively using historical information, without using the observed values from the 12 periods reserved for final evaluation.

**Stage 8: DCA Application and Optimization.** The forecast trajectory selected through OWA is provided to DCA as an external predictive guide, together with the available endogenous and exogenous variables. For each configuration proposed by Optuna, DCA is trained internally using MSE as the loss function and Adam as the optimizer. Once training is completed, the resulting configuration is evaluated using HEF, whose value serves as the external objective function guiding the hyperparameter search. The optimization considers four variable hyperparameters: number of training epochs, predictive conditioning intensity, residual correction scale, and latent conditioning intensity. Additionally, the guide dropout rate and the maximum deviation from the predictive reference remain fixed. The search spaces and established values are presented in Table 5.

**Table 5.** DCA hyperparameter search space.

| HYPERPARAMETER DEFINITION | PARAMETER IN CODE | SEARCH TYPE | SEARCH SPACE |
| --- | --- | --- | --- |
| Number of training epochs | epochs | Integer | 1 - 150 |
| Maximum predictive conditioning intensity | beta_max | Continuous | 0.50 – 0.90 |
| Residual correction scale | gamma_scale | Continuous | 0.10 – 0.40 |
| Guide dropout | selector_dropout_rate | Fixed | 0.00 |
| Maximum latent conditioning intensity | latent_beta_max | Continuous | 0.50 – 0.70 |
| Maximum deviation from the guide | max_deviation | Fixed | 0.10 |

For each configuration proposed by Optuna, DCA updates its neural parameters using MSE and Adam, while HEF evaluates its performance externally. This procedure distinguishes between the architecture's internal learning process and the optimization of its configuration.

**Stage 9: Ex Post Evaluation.** For each time series and partition configuration, four forecast trajectories are obtained: the original forecast selected using OWA and the refined forecasts generated by DNN-LSTM-DCA, TCN-Transformer-DCA, and TSMixer-TimeXer-DCA. All four trajectories are evaluated under identical conditions against the same 12 actual observations reserved for out-of-sample evaluation. These observations are excluded from model training, optimization, and selection. Performance is assessed using GRA, WAPE, and sMAPE to determine whether the DCA configurations improve upon the original OWA forecast, thereby providing empirical evidence to test the research hypothesis.

The analysis considers results by forecasting horizon, experimental partition (split), and overall performance. For GRA, the cumulative trajectory over the 12 periods is evaluated using descriptive statistics, rankings, and exploratory statistical comparisons based on Friedman and pairwise Wilcoxon tests with Holm–Bonferroni correction. Given the cumulative nature of GRA, consecutive horizons are not independent, which limits the inferential interpretation of these tests. For all three metrics, pairwise comparisons are conducted between OWA and each DCA configuration to identify the magnitude and frequency of the improvements obtained.

The overall evaluation consolidates the results from the three partitions using the median for each time series, avoiding the treatment of splits as independent observations. Statistical significance is assessed using Wilcoxon tests at a significance level of 0.05, with Holm–Bonferroni adjustment. Results are analyzed both in aggregate and according to the structural demand classification to determine which configurations exhibit statistically significant improvements and more consistent performance.

**Stage 10: Results Analysis.** The results analysis compares the performance of the OWA predictive guide with the three architectural configurations: DNN-LSTM-DCA, TCN-Transformer-DCA, and TSMixer-TimeXer-DCA, using GRA, WAPE, and sMAPE. The results are organized by dataset, structural demand classification, training-to-test partition, and forecasting horizon.

Performance differences relative to OWA are analyzed by considering the magnitude of improvements, their frequency across the evaluated time series, and the consistency of results across different partitions. The interpretation is complemented by the statistical significance tests defined in Stage 9, allowing the identification of DCA configurations that exhibit significant improvements and more stable performance under different experimental conditions.

### 3.8. Experimental Protocol

The nine datasets and three training-to-test partition configurations yield 27 main experimental configurations. Each configuration follows the same sequence: temporal splitting, training and optimization of candidate models, generation of multi-horizon forecasts, OWA-based selection, training and optimization of the three DCA configurations, and evaluation using GRA, WAPE, and sMAPE. The forecasting horizon remains fixed at $H = 12$ periods, with only the time unit adapted to the original frequency of each dataset. This standardization ensures comparable experimental conditions across datasets and partitions.

### 3.9. Hardware and Software

The experiments were implemented in Python using a common environment for forecasting, machine learning, and deep learning. Statistical models were implemented using Statsmodels (Seabold & Perktold, 2010), while regression and machine learning methods employed Scikit-learn (Pedregosa et al., 2011). Gradient boosting models were implemented using XGBoost and CatBoost (T. Chen & Guestrin, 2016; Prokhorenkova et al., 2018).

Neural architectures were implemented using TensorFlow, Keras, and PyTorch (Abadi et al., 2016; Chollet, 2015; Paszke et al., 2019). Data manipulation and analysis were performed using Pandas, NumPy, and SciPy (Harris et al., 2020; Virtanen et al., 2020), while visualization employed Matplotlib and Seaborn (Hunter, 2007; Waskom, 2021). Automatic hyperparameter optimization was performed using Optuna (Akiba et al., 2019).

The experiments were executed through Jupyter Notebooks within a Conda environment, using Python 3.13.9 on Ubuntu Linux with a 64-bit x86 architecture. The computing system was equipped with an AMD Ryzen AI 9 HX 370 processor featuring 12 physical cores and 24 threads, 32 GB of LPDDR5X memory, an NVIDIA GeForce RTX 5070 Laptop GPU with 8 GB of GDDR7 memory, and 2 TB of M.2 NVMe PCIe 4.0 storage.

## 4. Results

The results are presented according to the four structural demand classifications (Smooth, Intermittent, Erratic, and Lumpy) and the three experimental partitions (91:9, 80:20, and 70:30). OWA forecasts are compared with the three DCA configurations using GRA, sMAPE, and WAPE, considering their evolution across the twelve forecasting horizons and the statistical differences observed.

### 4.1. Results for Smooth Demand

Figures 3, 4, and 5 present the evolution of GRA, sMAPE, and WAPE for Smooth demand series. For GRA, the three DCA configurations exhibit trajectories close to OWA, with TSMixer-TimeXer-DCA achieving the highest average curve value (0.92930), compared with 0.92825 for OWA. For sMAPE and WAPE, the DCA configurations generally yield lower values than the original predictive guide, with differences varying across experimental partitions and forecasting horizons.

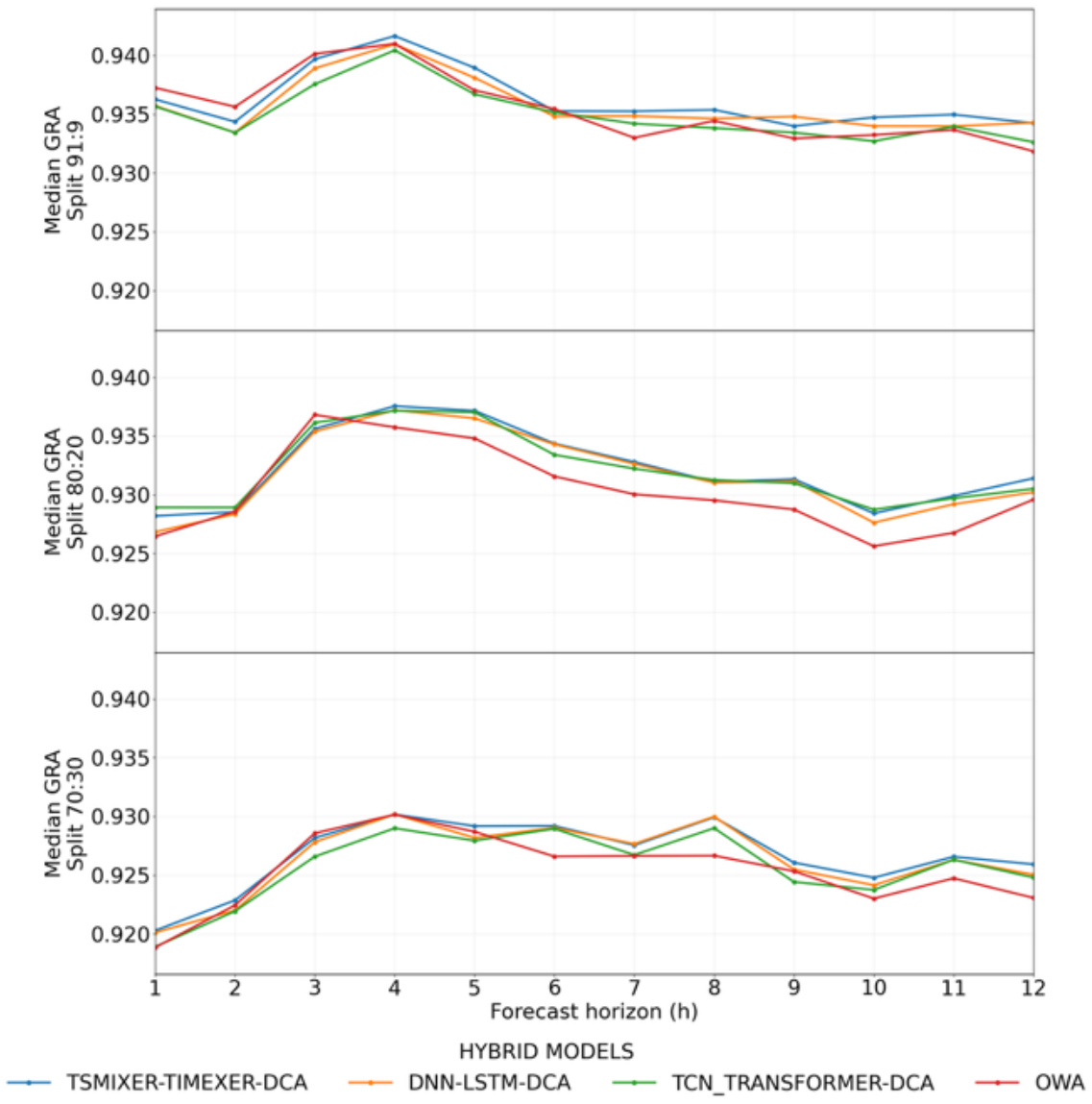

**Figure 3.** Evolution of median GRA by forecasting horizon and partition for Smooth demand series.

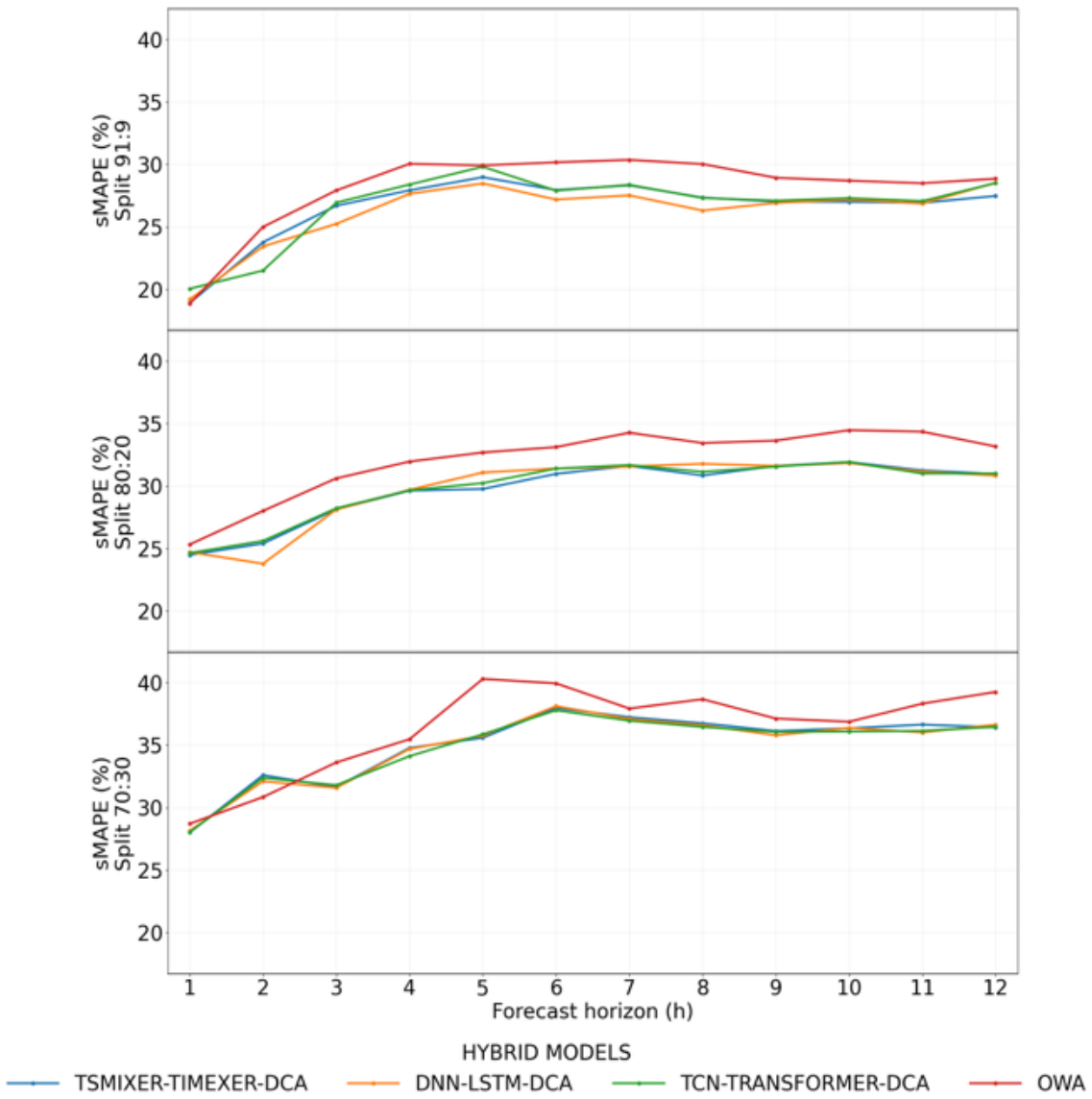

**Figure 4.** Evolution of median sMAPE by forecasting horizon and partition for Smooth demand series.

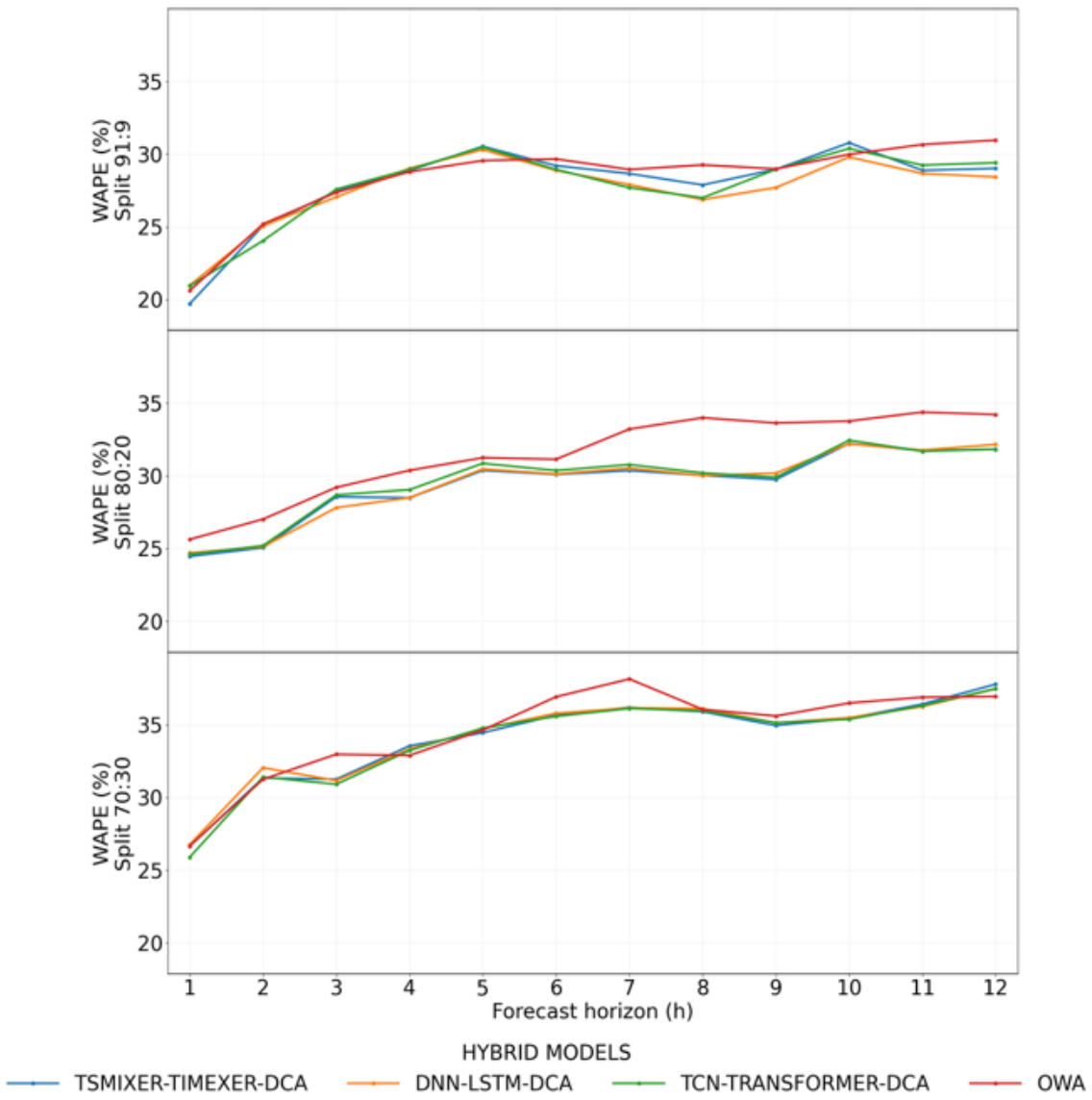

**Figure 5.** Evolution of median WAPE by forecasting horizon and partition for Smooth demand series.

In the consolidated overall analysis, DNN-LSTM-DCA achieves the lowest median WAPE (12.092) and sMAPE (12.206), compared with 12.362 and 12.564 for OWA, respectively. Pairwise Wilcoxon comparisons with Holm-Bonferroni adjustment indicate statistically significant differences relative to OWA for all three DCA configurations on both metrics.

## 4.2. Results for Intermittent Demand

Figures 6, 7, and 8 present the results for Intermittent demand series. The GRA trajectories exhibit a progressive decline as the forecasting horizon increases, with similar values across the four alternatives. TCN-Transformer-DCA achieves the highest average GRA curve value (0.65949), compared with 0.65330 for OWA.

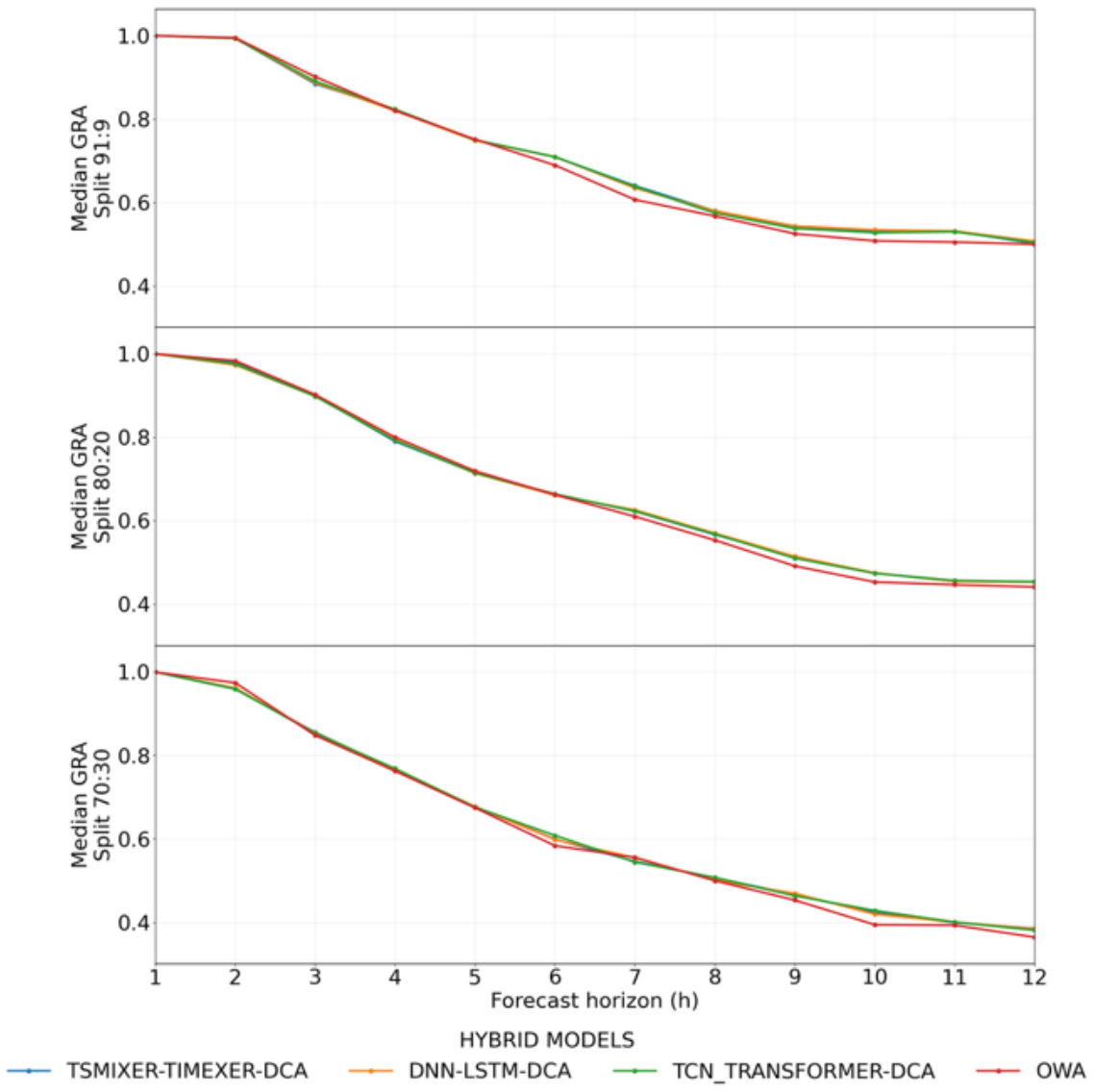

**Figure 6.** Evolution of median GRA by forecasting horizon and partition for Intermittent demand series.

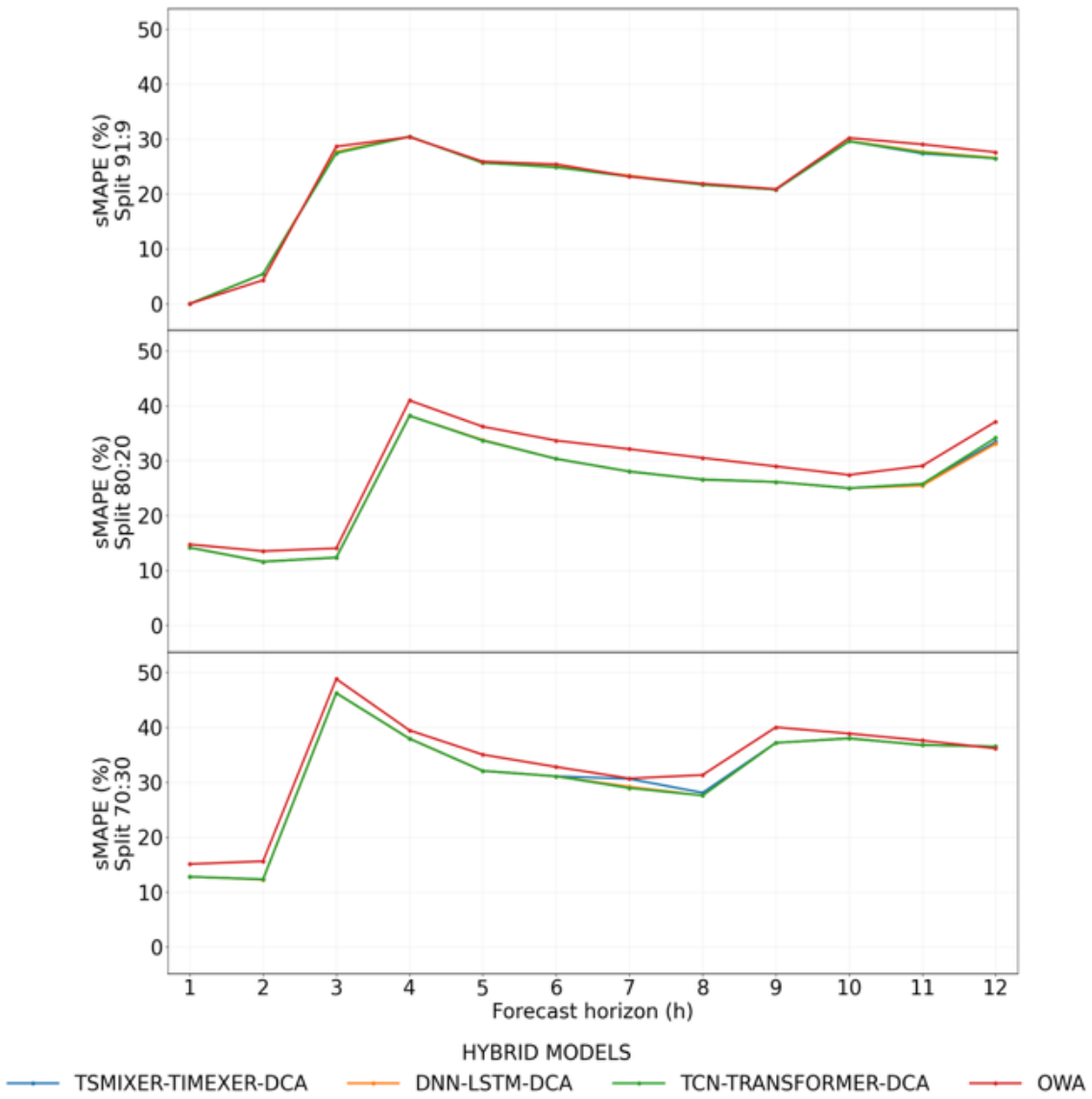

**Figure 7.** Evolution of median sMAPE by forecasting horizon and partition for Intermittent demand series.

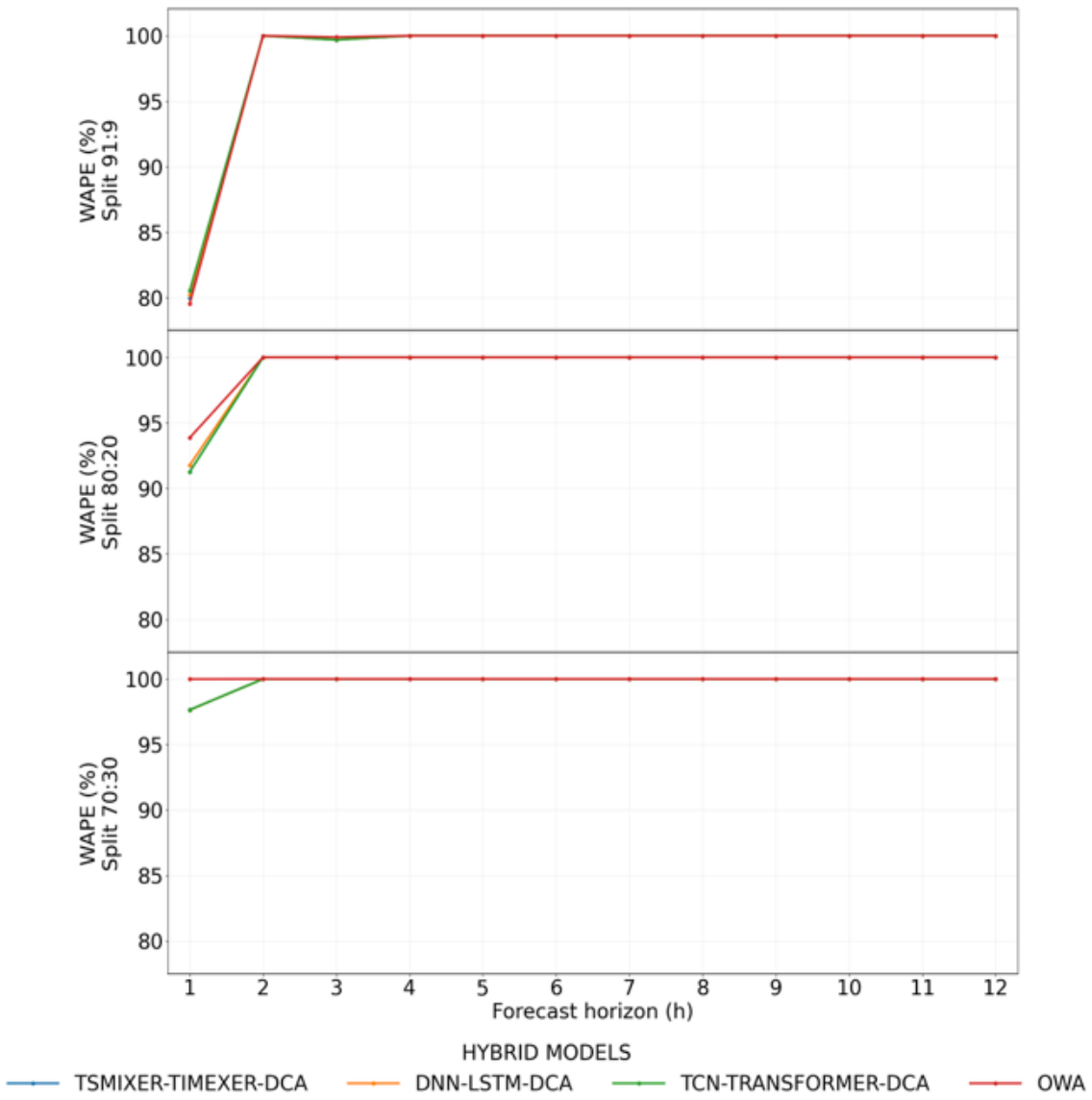

**Figure 8.** Evolution of median WAPE by forecasting horizon and partition for Intermittent demand series.

For WAPE, all four alternatives exhibit an overall median of 100. Nevertheless, pairwise Wilcoxon comparisons with Holm-Bonferroni correction identify statistically significant differences relative to OWA for all three DCA configurations.

### 4.3. Results for Erratic Demand

Figures 9, 10, and 11 present the behavior of the three evaluation metrics for Erratic demand series. For GRA, TSMixer-TimeXer-DCA achieves the highest average curve value (0.56474), followed by DNN-LSTM-DCA (0.56390) and TCN-Transformer-DCA (0.56389), compared with 0.55452 for OWA. The sMAPE and WAPE trajectories exhibit differences across configurations that vary according to the experimental partition and forecasting horizon.

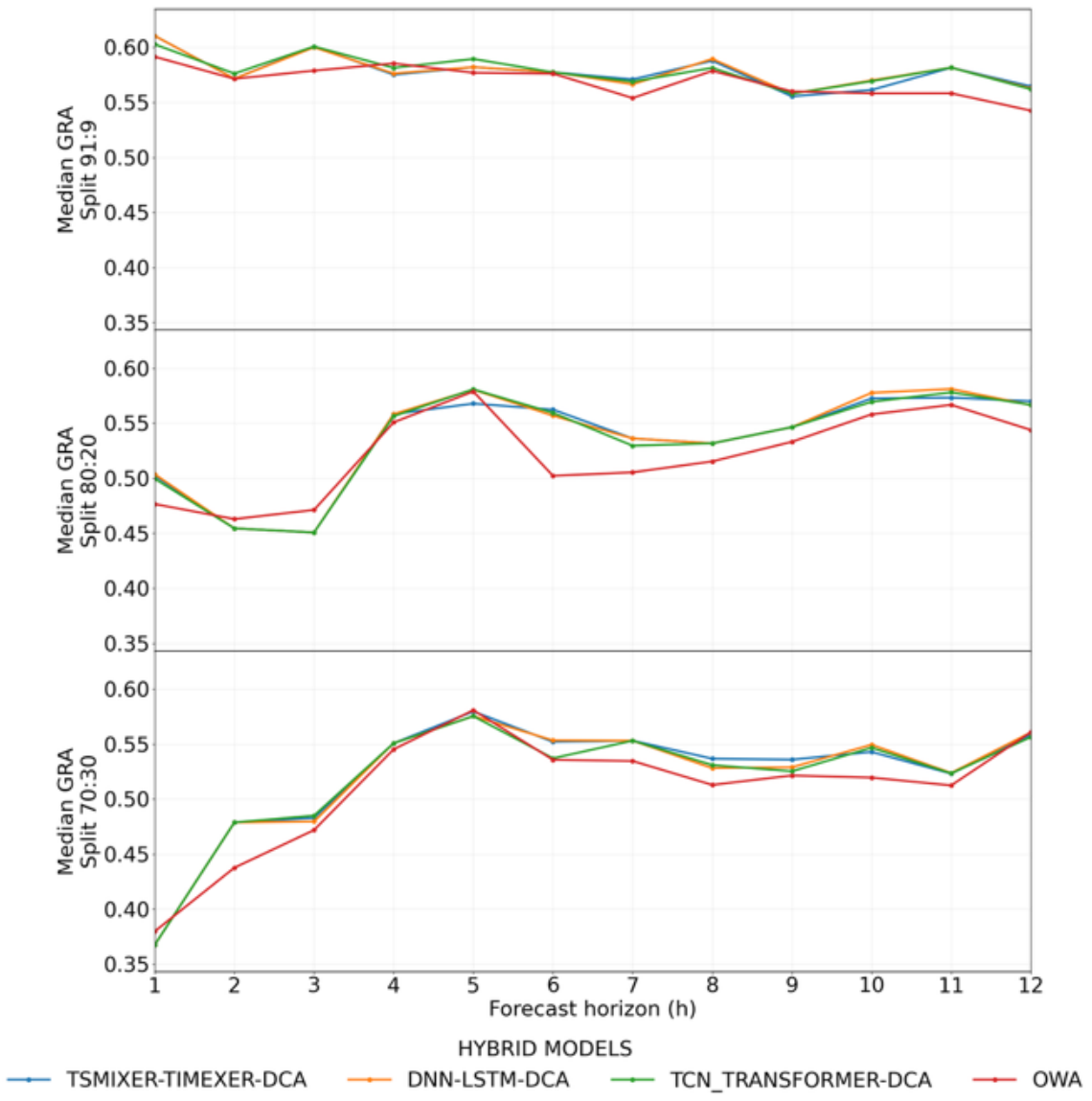

**Figure 9.** Evolution of median GRA by forecasting horizon and partition for Erratic demand series.

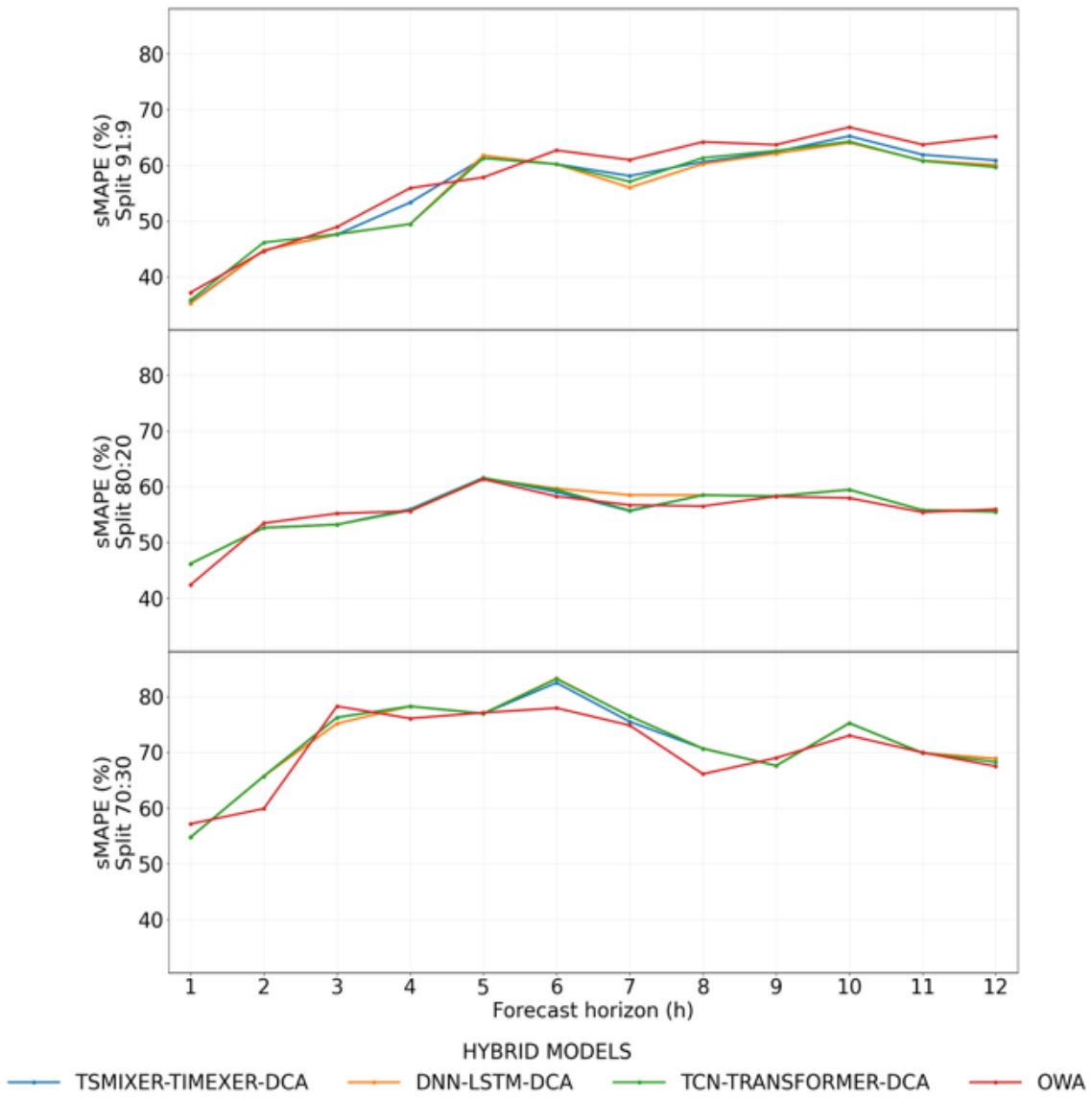

**Figure 10.** Evolution of median *sMAPE* by forecasting horizon and partition for Erratic demand series.

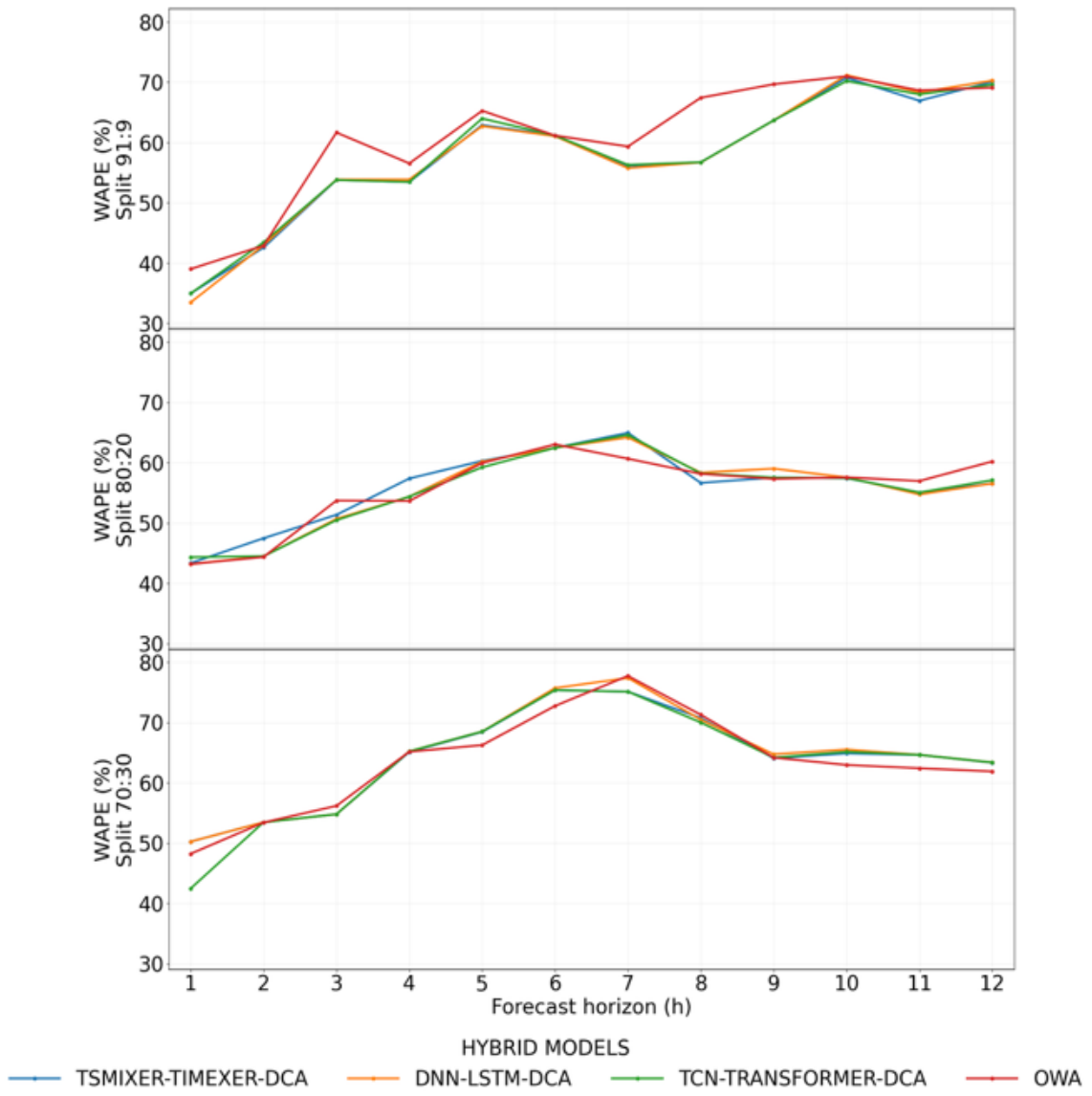

**Figure 11.** Evolution of median WAPE by forecasting horizon and partition for Erratic demand series.

In the consolidated overall evaluation, the Friedman tests identify no statistically significant differences for WAPE ($p = 0.7549$) or sMAPE ($p = 0.3243$).

## 4.4. Results for Lumpy Demand

Figures 12, 13, and 14 present the results for Lumpy demand series. For GRA, all four alternatives exhibit a progressive decline across the twelve forecasting horizons. TCN-Transformer-DCA achieves the highest average curve value (0.43799), compared with 0.43138 for OWA.

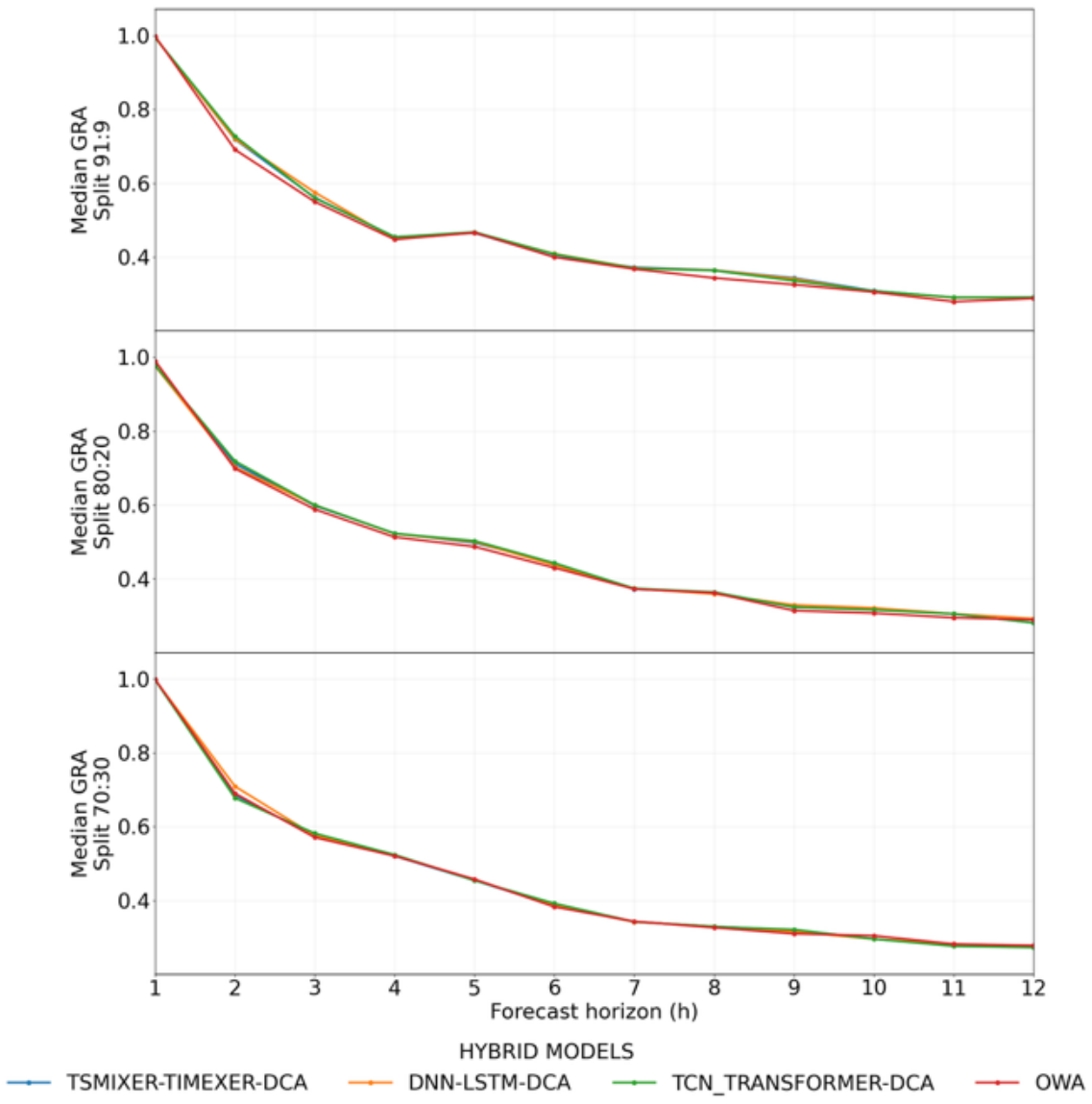

**Figure 12.** Evolution of median GRA by forecasting horizon and partition for Lumpy demand series.

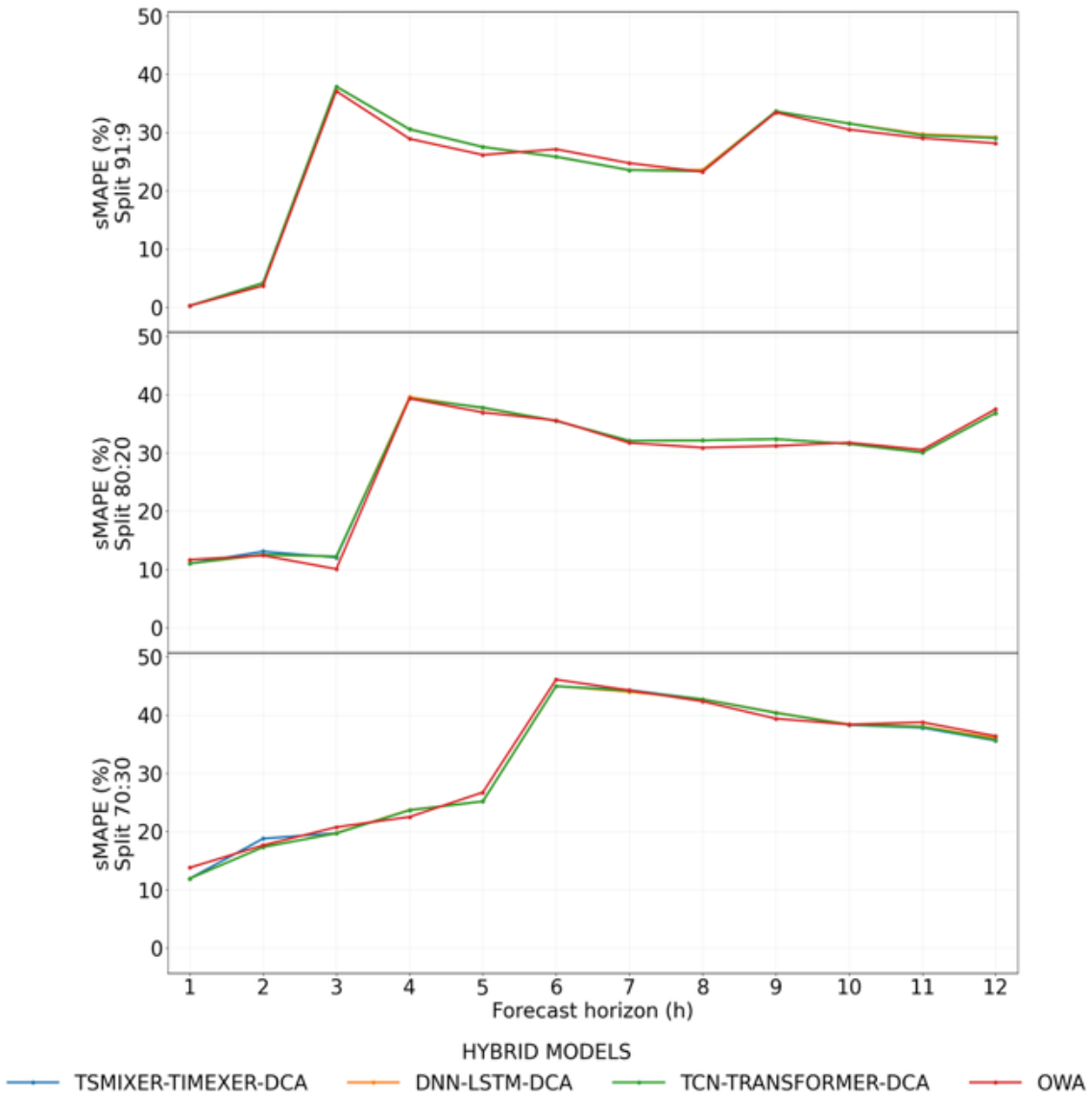

**Figure 13.** Evolution of median sMAPE by forecasting horizon and partition for Lumpy demand series.

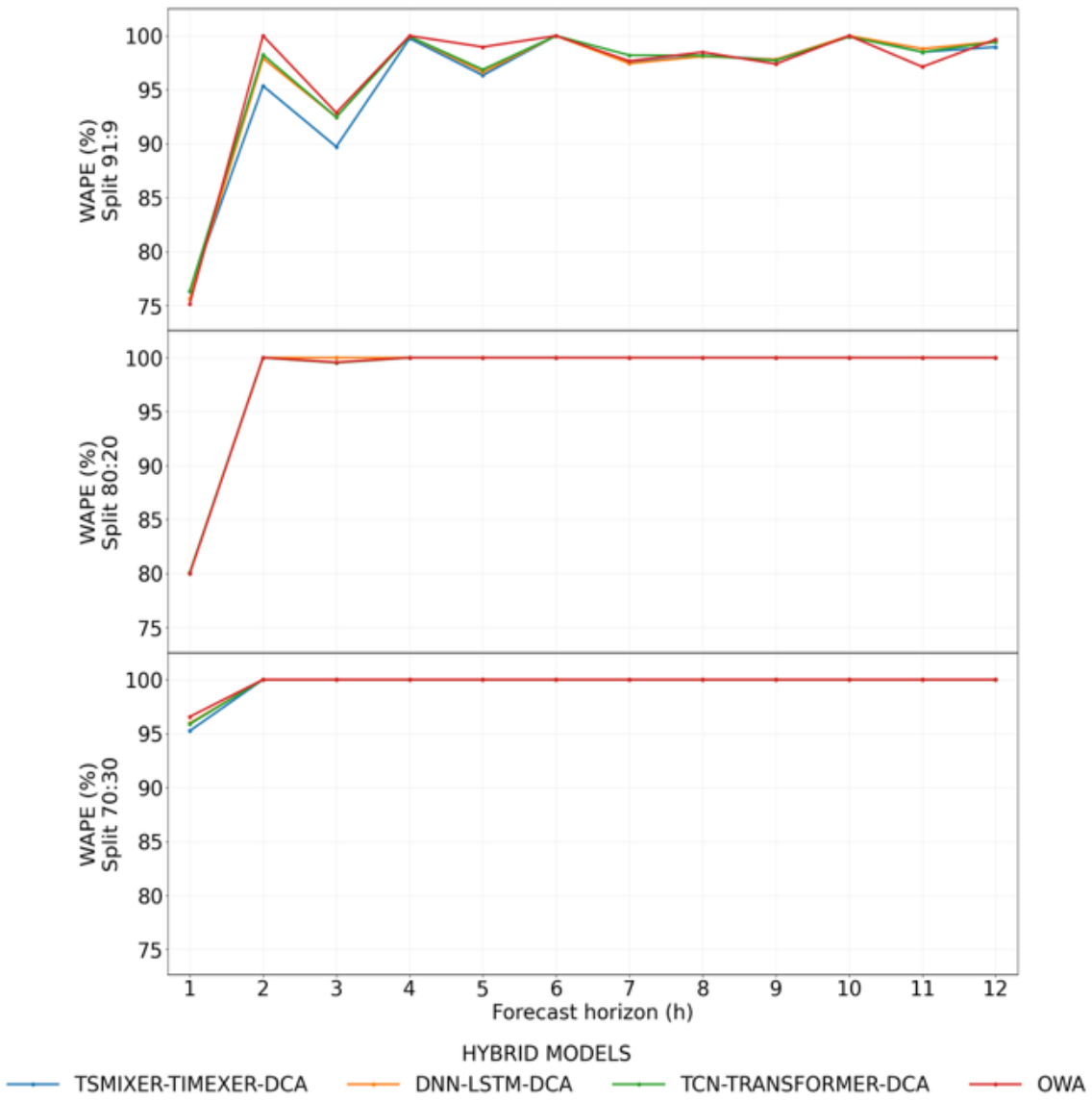

**Figure 14.** Evolution of median WAPE by forecasting horizon and partition for Lumpy demand series.

For WAPE, the overall median is 100 for all four alternatives. For sMAPE, OWA achieves the lowest overall median (68.264), followed by DNN-LSTM-DCA (68.377), TCN-Transformer-DCA (68.671), and TSMixer-TimeXer-DCA (69.588). The overall Friedman tests identify no statistically significant differences for WAPE ($p = 0.9544$) or sMAPE ($p = 0.2162$).

## 4.5. Consolidated Statistical Comparison

Table 6 summarizes the average of the twelve points in each median GRA curve. Across all four demand classifications, the three DCA configurations achieve higher average curve values than OWA. In the consolidated results, TSMixer-TimeXer-DCA records the highest value (0.86253), followed by TCN-Transformer-DCA (0.86243), DNN-LSTM-DCA (0.86203), and OWA (0.85842).

The overall Friedman comparison of the curves yields $p = 0.0321$. Given the cumulative nature of GRA and the resulting dependence between consecutive horizons, this result should be interpreted as exploratory statistical evidence. The descriptive improvements observed across the three DCA configurations provide evidence of their ability to refine the cumulative volume of the original forecast trajectory. In Table 6, each value summarizes the twelve horizons of the corresponding median curve and is not equivalent to the median final GRA across individual time series.

**Table 6.** Average of median GRA curves by demand classification.

| CLASS | OWA | DNN-LSTM-DCA | TCN-Transformer-DCA | TSMixer-TimeXer-DCA |
|---|---|---|---|---|
| Smooth | 0.92825 | 0.92882 | 0.92891 | 0.92930 |
| Intermittent | 0.65330 | 0.65866 | 0.65949 | 0.65925 |
| Erratic | 0.55452 | 0.56390 | 0.56389 | 0.56474 |
| Lumpy | 0.43138 | 0.43636 | 0.43799 | 0.43719 |
| Consolidated | 0.85842 | 0.86203 | 0.86243 | 0.86253 |

By structural demand classification, the exploratory Friedman comparisons of the cumulative GRA curves yield p-values of 0.0024 for Smooth, 0.6274 for Intermittent, 0.1384 for Erratic, and 0.8614 for Lumpy demand. These results suggest more pronounced differences among forecast trajectories for Smooth demand. Nevertheless, all three DCA configurations exhibit descriptive improvements over OWA across the four demand classifications.

Table 7 presents the aggregated WAPE and sMAPE medians by experimental partition. All three DCA configurations achieve lower values than OWA for both metrics across all three partitions. For WAPE, DNN-LSTM-DCA records the lowest value in all three splits. For sMAPE, the lowest values are obtained by TCN-Transformer-DCA (91:9), TSMixer-TimeXer-DCA (80:20), and DNN-LSTM-DCA (70:30). In Table 7, WAPE includes 4,400 comparable time series, whereas sMAPE includes 5,333 comparable time series in each partition. This difference results from the exclusion of time series with zero cumulative observed demand, for which WAPE is undefined. Lower values indicate lower forecasting errors.

**Table 7.** Median WAPE and sMAPE by experimental partition (%).

| METRIC | SPLIT | OWA | DNN-LSTM-DCA | TCN-Transformer-DCA | TSMixer-TimeXer-DCA |
|---|---|---|---|---|---|
| WAPE | 91:9 | 63.254 | 61.456 | 61.548 | 61.479 |
| WAPE | 80:20 | 63.650 | 62.565 | 62.714 | 62.674 |
| WAPE | 70:30 | 63.879 | 63.043 | 63.109 | 63.083 |
| sMAPE | 91:9 | 25.001 | 24.326 | 24.309 | 24.386 |
| sMAPE | 80:20 | 24.900 | 24.510 | 24.488 | 24.441 |
| sMAPE | 70:30 | 27.732 | 26.826 | 26.865 | 26.955 |

Friedman tests performed for each partition detect overall differences among the four alternatives for both WAPE and sMAPE ($p < 0.05$ in all six tests). Pairwise Wilcoxon comparisons against OWA, with Holm correction, are statistically significant for all three DCA configurations, for both metrics and across all three partitions (adjusted $p < 0.001$).

Table 8 presents the overall results after consolidating the splits using the median for each time series. For WAPE, TCN-Transformer-DCA achieves the lowest median (61.0799), whereas TSMixer-TimeXer-DCA records the lowest sMAPE (24.0165). Friedman tests identify overall differences for both metrics, and pairwise Wilcoxon comparisons with Holm correction yield statistically significant differences relative to OWA for all three DCA configurations (adjusted $p < 0.001$). In Table 8, the unit of analysis is the time series identified by dataset and SKU, with the three partitions consolidated beforehand. The sample sizes are $n = 4,400$ for WAPE and $n = 5,333$ for sMAPE. The reported p-values correspond to overall comparisons among the four alternatives.

**Table 8.** Consolidated overall medians of WAPE and sMAPE (%).

| METRIC | OWA | DNN-LSTM-DCA | TCN-Transformer-DCA | TSMixer-TimeXer-DCA | p Friedman |
| --- | --- | --- | --- | --- | --- |
| WAPE | 61.6011 | 61.1809 | 61.0799 | 61.2630 | $1.33 \times 10^{-13}$ |
| sMAPE | 24.4183 | 24.0478 | 24.0877 | 24.0165 | $6.75 \times 10^{-6}$ |

## 5. Discussion

The results support the potential of DCA as a hybrid neural architecture for refining multi-horizon forecasts. In this study, the input predictive signal was obtained through OWA-based selection and used as a reference to evaluate three neural configurations. Unlike approaches focused exclusively on generating new forecasts, DCA incorporates conditioned learning mechanisms to refine an existing trajectory, considering both its temporal behavior and cumulative volume. This approach is related to previous research on correcting previously generated forecasts (Mouatadid et al., 2023; Yeon et al., 2026; Zhang et al., 2023).

The evaluation of GRA constitutes a central aspect of the findings, as it enables the assessment of cumulative volumetric coherence across the twelve future periods. The three DCA configurations achieved consolidated averages of the median curves ranging from 0.86203 to 0.86253, compared with 0.85842 for the original predictive signal. The overall Friedman comparison yielded $p = 0.0321$, which is interpreted as exploratory statistical evidence given the cumulative nature of GRA and the dependence between consecutive horizons. Additionally, all three DCA configurations exhibited statistically significant aggregate reductions in WAPE and sMAPE relative to the input signal. The combined evidence supports the ability of DCA to refine existing forecasts and reinforces the relevance of jointly evaluating temporal accuracy and volumetric coherence (Gneiting, 2011; Strøm & Gundersen, 2024).

The robustness of the proposed architecture was examined using nine heterogeneous datasets, three experimental partitions, and common hyperparameter search spaces, while maintaining a maximum deviation of 10% from positive values of the original predictive signal. All three configurations achieved favorable aggregate results, although their performance varied across datasets and demand classifications. Descriptive improvements in GRA were observed across all four classifications, with the exploratory Friedman comparison yielding $p = 0.0024$ for Smooth demand. Accordingly, the consolidated results support the refinement capabilities of the architecture under the evaluated conditions without establishing uniform improvements across all time series.

The application of common experimental criteria enabled the performance of DCA to be examined without designing dataset-specific search spaces. This approach facilitates result comparability, although it does not necessarily represent the best achievable performance in individual applications. Therefore, adjusting the hyperparameters and deviation margin according to dataset characteristics represents a potential optimization strategy that requires further evaluation. The 10% deviation limit is also relevant, as the observed improvements were obtained through corrections constrained relative to the initial forecast.

Another contribution concerns the modularity of DCA. Its structure allows different neural architectures to be incorporated into BN1, which primarily focuses on feature extraction and transformation, and BN2, which models temporal dependencies. The DNN-LSTM-DCA, TCN-Transformer-DCA, and TSMixer-TimeXer-DCA combinations enabled this property to be evaluated while preserving the general conditioning and refinement mechanisms. This flexibility allows the integration of other compatible neural architectures without restricting DCA to the combinations examined in this study, although their effectiveness will require experimental validation.

Regarding the identified research gap, the findings support the feasibility of an architecture that uses external forecasts as input signals to learn temporal and volumetric corrections under explicit constraints. The evidence obtained supports the research hypothesis within the experimental scope and establishes DCA as a complementary alternative to conventional forecast generation procedures. The experimental design focuses on evaluating DCA as an integrated architecture, consistent with the research hypothesis. Quantifying the individual contribution of its components through ablation studies and evaluating its performance with alternative sources of predictive signals remain directions for future research.

## 6. Conclusions

This study proposed and evaluated DCA, a hybrid and modular neural architecture for refining multi-horizon demand forecasts. Its main contribution lies in using a previously generated predictive signal to learn corrections through double neural conditioning, volumetric adjustment, and deviation control, without conceptually depending on the procedure used to generate that signal.

The experimental evaluation, conducted on nine datasets with different demand structures, three experimental partitions, and a twelve-period forecasting horizon, provided favorable evidence of DCA's refinement capabilities. All three neural configurations exhibited consolidated descriptive improvements in GRA and statistically significant aggregate reductions in WAPE and sMAPE relative to the initial predictive signal. These findings support the research hypothesis and contribute to addressing the identified research gap concerning the temporal and volumetric refinement of existing forecasts.

The results also provide evidence of robustness and architectural flexibility, as they were obtained using common hyperparameter search spaces, different neural combinations, and a 10% correction limit for positive values of the predictive signal. However, differences across datasets and demand classifications indicate that consolidated performance does not necessarily reflect the results of individual applications. Furthermore, DCA's modularity allows additional architectures for feature extraction and temporal modeling to be incorporated, provided they are compatible with its conditioning mechanisms.

Future research should evaluate dataset-specific hyperparameter configurations and different deviation limits to determine their influence on predictive performance. Other relevant directions include incorporating alternative sources of predictive signals, exploring additional neural combinations, extending the evaluation horizons, and conducting ablation studies to quantify the individual contribution of DCA components. Finally, the operational impact of the architecture should be assessed using indicators associated with procurement, inventory management, and replenishment.

In conclusion, DCA represents a promising and extensible alternative for improving previously generated multi-horizon forecasts. The experimental evidence supports its refinement potential under heterogeneous conditions and common constraints, while dataset-specific calibration offers an opportunity to improve its performance and applicability.

## CRediT authorship contribution statement

**Adolfo González**: Conceptualization, Methodology, Software, Writing – original draft, Investigation, Supervision, Writing – review & editing. **Victor Parada:** Writing – review & editing.

## Declaration of competing interest

The authors declare that they have no known competing financial interests or personal relationships that could have appeared to influence the work reported in this paper.

## Funding

This research received no external funding.

## Data availability

The datasets analyzed in this study are publicly available from the following sources: Walmart (Yasser, 2021), M5 (Makridakis et al., 2022), BRAF (de Haan, 2021a), M4 (Makridakis et al., 2018), Beer (Kilts Center for Marketing, n.d.), MAN (de Haan, 2021b), M3 (Makridakis & Hibon, 2000), Analgesics, and Cheeses (Kilts Center for Marketing, n.d.).

## References

Abadi, M., Barham, P., Chen, J., Chen, Z., Davis, A., Dean, J., Devin, M., Ghemawat, S., Irving, G., Isard, M., Kudlur, M., Levenberg, J., Monga, R., Moore, S., Murray, D. G., Steiner, B., Tucker, P., Vasudevan, V., Warden, P., … Zheng, X. (2016). *TensorFlow: A System for Large-Scale Machine Learning*. 265–283. https://www.usenix.org/conference/osdi16/technical-sessions/presentation/abadi

Akiba, T., Sano, S., Yanase, T., Ohta, T., & Koyama, M. (2019). Optuna: A Next-generation Hyperparameter Optimization Framework. *Proceedings of the 25th ACM SIGKDD International Conference on Knowledge Discovery & Data Mining*, 2623–2631. https://doi.org/10.1145/3292500.3330701

Altman, N. S. (1992). An Introduction to Kernel and Nearest-Neighbor Nonparametric Regression. *The American Statistician*, *46*(3), 175–185. https://doi.org/10.1080/00031305.1992.10475879

Bai, S., Kolter, J. Z., & Koltun, V. (2018). *An Empirical Evaluation of Generic Convolutional and Recurrent Networks for Sequence Modeling* (Version 2). arXiv. https://doi.org/10.48550/ARXIV.1803.01271

Ben Taieb, S., Bontempi, G., Atiya, A. F., & Sorjamaa, A. (2012). A review and comparison of strategies for multi-step ahead time series forecasting based on the NN5 forecasting competition. *Expert Systems with Applications*, *39*(8), 7067–7083. https://doi.org/10.1016/j.eswa.2012.01.039

Box, G. E. P., Jenkins, G. M., Reinsel, G. C., & Ljung, G. M. (2015). *Time Series Analysis: Forecasting and Control*. John Wiley & Sons.

Breiman, L. (2001). Random Forests. *Machine Learning*, *45*(1), 5–32. https://doi.org/10.1023/A:1010933404324

Breiman, L., Friedman, J., Olshen, R. A., & Stone, C. J. (2017). *Classification and regression trees*. Chapman and Hall/CRC.

Brown, R. G. (1959). *Statistical forecasting for inventory control*.

Cerqueira, V., Torgo, L., & Bontempi, G. (2024). Instance-based meta-learning for conditionally dependent univariate multi-step forecasting. *International Journal of Forecasting*, *40*(4), 1507–1520. https://doi.org/10.1016/j.ijforecast.2023.12.010

Chen, S.-A., Li, C.-L., Arik, S. O., Yoder, N. C., & Pfister, T. (2023). TSMixer: An All-MLP Architecture for Time Series Forecast-ing. *Transactions on Machine Learning Research*. https://openreview.net/forum?id=wbpxTuXgm0

Chen, T., & Guestrin, C. (2016). XGBoost: A Scalable Tree Boosting System. *Proceedings of the 22nd ACM SIGKDD International Conference on Knowledge Discovery and Data Mining*, 785–794. https://doi.org/10.1145/2939672.2939785

Cho, K., Van Merrienboer, B., Gulcehre, C., Bahdanau, D., Bougares, F., Schwenk, H., & Bengio, Y. (2014). Learning Phrase Representations using RNN Encoder–Decoder for Statistical Machine Translation. *Proceedings of the 2014 Conference on Empirical Methods in Natural Language Processing (EMNLP)*, 1724–1734. https://doi.org/10.3115/v1/D14-1179

Chollet, F. (2015). *Keras* [Python]. https://github.com/fchollet/keras

de Haan, D. (2021a). *BRAF dataset* [Data set]. GitHub. https://github.com/danieldehaan96/spdf

de Haan, D. (2021b). *MAN dataset* [Data set]. GitHub. https://github.com/danieldehaan96/spdf

Fildes, R., Goodwin, P., & De Baets, S. (2025). Forecast value added in demand planning. *International Journal of Forecasting*, *41*(2), 649–669. https://doi.org/10.1016/j.ijforecast.2024.07.006

Fildes, R., & Petropoulos, F. (2015). Simple versus complex selection rules for forecasting many time series. *Journal of Business Research*, *68*(8), 1692–1701. https://doi.org/10.1016/j.jbusres.2015.03.028

Friedman, J. H. (2001). Greedy function approximation: A gradient boosting machine. *The Annals of Statistics*, *29*(5). https://doi.org/10.1214/aos/1013203451

Gneiting, T. (2011). Making and Evaluating Point Forecasts. *Journal of the American Statistical Association*, *106*(494), 746–762. https://doi.org/10.1198/jasa.2011.r10138

González, A., & Parada, V. (2026). Hierarchical evaluation function: A multi-metric approach for optimizing demand forecasting models. *Expert Systems with Applications*, *311*, 131289. https://doi.org/10.1016/j.eswa.2026.131289

Goodfellow, I., Bengio, Y., Courville, A., & Bengio, Y. (2016). *Deep learning* (Vol. 1, Issue 2). MIT press Cambridge.

Graves, A., & Schmidhuber, J. (2005). Framewise phoneme classification with bidirectional LSTM and other neural network architectures. *Neural Networks*, *18*(5–6), 602–610. https://doi.org/10.1016/j.neunet.2005.06.042

Gutierrez, R. S., Solis, A. O., & Mukhopadhyay, S. (2008). Lumpy demand forecasting using neural networks. *International Journal of Production Economics*, *111*(2), 409–420. https://doi.org/10.1016/j.ijpe.2007.01.007

Harris, C. R., Millman, K. J., Van Der Walt, S. J., Gommers, R., Virtanen, P., Cournapeau, D., Wieser, E., Taylor, J., Berg, S., Smith, N. J., Kern, R., Picus, M., Hoyer, S., Van Kerkwijk, M. H., Brett, M., Haldane, A., Del Río, J. F., Wiebe, M., Peterson, P., … Oliphant, T. E. (2020). Array programming with NumPy. *Nature*, *585*(7825), 357–362. https://doi.org/10.1038/s41586-020-2649-2

Haykin, S. (1994). *Neural networks: A comprehensive foundation*. Prentice hall PTR.

Hochreiter, S., & Schmidhuber, J. (1997). Long Short-Term Memory. *Neural Computation*, *9*(8), 1735–1780. https://doi.org/10.1162/neco.1997.9.8.1735

Hoerl, A. E., & Kennard, R. W. (1970). Ridge Regression: Biased Estimation for Nonorthogonal Problems. *Technometrics*, *12*(1), 55–67. https://doi.org/10.1080/00401706.1970.10488634

Huber, P. J. (1964). Robust Estimation of a Location Parameter. *The Annals of Mathematical Statistics*, *35*(1), 73–101. https://doi.org/10.1214/aoms/1177703732

Hunter, J. D. (2007). Matplotlib: A 2D Graphics Environment. *Computing in Science & Engineering*, *9*(3), 90–95. https://doi.org/10.1109/MCSE.2007.55

Hyndman, R. J., & Koehler, A. B. (2006). Another look at measures of forecast accuracy. *International Journal of Forecasting*, *22*(4), 679–688. https://doi.org/10.1016/j.ijforecast.2006.03.001

Kilts Center for Marketing. (n.d.). *Dominick’s Dataset* [Data set]. The University of Chicago Booth School of Business. Retrieved https://www.chicagobooth.edu/research/kilts/research-data/dominicks

Kolassa, S. (2020). Why the “best” point forecast depends on the error or accuracy measure. *International Journal of Forecasting*, *36*(1), 208–211. https://doi.org/10.1016/j.ijforecast.2019.02.017

Kourentzes, N., Barrow, D. K., & Crone, S. F. (2014). Neural network ensemble operators for time series forecasting. *Expert Systems with Applications*, *41*(9), 4235–4244. https://doi.org/10.1016/j.eswa.2013.12.011

Lim, B., Arık, S. Ö., Loeff, N., & Pfister, T. (2021). *Temporal Fusion Transformers for interpretable multi-horizon time series forecasting*.

MacKay, D. J. C. (1992). Bayesian Interpolation. *Neural Computation*, *4*(3), 415–447. https://doi.org/10.1162/neco.1992.4.3.415

Makridakis, S., & Hibon, M. (2000). The M3-Competition: Results, conclusions and implications. *International Journal of Forecasting*, *16*(4), 451–476. https://doi.org/10.1016/S0169-2070(00)00057-1

Makridakis, S., & Petropoulos, F. (2020). The M4 competition: Conclusions. *International Journal of Forecasting*, *36*(1), 224–227. https://doi.org/10.1016/j.ijforecast.2019.05.006

Makridakis, S., Spiliotis, E., & Assimakopoulos, V. (2018). The M4 Competition: Results, findings, conclusion and way forward. *International Journal of Forecasting*, *34*(4), 802–808. https://doi.org/10.1016/j.ijforecast.2018.06.001

Makridakis, S., Spiliotis, E., & Assimakopoulos, V. (2022). M5 accuracy competition: Results, findings, and conclusions. *International Journal of Forecasting*, *38*(4), 1346–1364. https://doi.org/10.1016/j.ijforecast.2021.11.013

Meisenbacher, S., Turowski, M., Phipps, K., Rätz, M., Müller, D., Hagenmeyer, V., & Mikut, R. (2022). Review of automated time series forecasting pipelines. *WIREs Data Mining and Knowledge Discovery*, *12*(6), e1475. https://doi.org/10.1002/widm.1475

Montero-Manso, P., Athanasopoulos, G., Hyndman, R. J., & Talagala, T. S. (n.d.). *FFORMA: Feature-based forecast model averaging*.

Montgomery, D. C., Peck, E. A., & Vining, G. G. (2021). *Introduction to linear regression analysis*. John Wiley & Sons.

Mouatadid, S., Orenstein, P., Flaspohler, G., Cohen, J., Oprescu, M., Fraenkel, E., & Mackey, L. (2023). Adaptive bias correction for improved subseasonal forecasting. *Nature Communications*, *14*(1), 3482. https://doi.org/10.1038/s41467-023-38874-y

Paszke, A., Gross, S., Massa, F., Lerer, A., Bradbury, J., Chanan, G., Killeen, T., Lin, Z., Gimelshein, N., Antiga, L., Desmaison, A., Kopf, A., Yang, E., DeVito, Z., Raison, M., Tejani, A., Chilamkurthy, S., Steiner, B., Fang, L., … Chintala, S. (2019). PyTorch: An Imperative Style, High-Performance Deep Learning Library. In H. Wallach, H. Larochelle, A. Beygelzimer, F. d’Alché-Buc, E. Fox, & R. Garnett (Eds.), *Advances in Neural Information Processing Systems* (Vol. 32). Curran Associates, Inc. https://proceedings.neurips.cc/paper_files/paper/2019/file/bdbca288fee7f92f2bfa9f7012727740-Paper.pdf

Pedregosa, F., Varoquaux, G., Gramfort, A., Michel, V., Thirion, B., Grisel, O., Blondel, M., Prettenhofer, P., Weiss, R., Dubourg, V., Vanderplas, J., Passos, A., Cournapeau, D., Brucher, M., Perrot, M., & Duchesnay, É. (2011). Scikit-learn: Machine Learning in Python. *Journal of Machine Learning Research*, *12*(85), 2825–2830.

Prokhorenkova, L., Gusev, G., Vorobev, A., Dorogush, A. V., & Gulin, A. (2018). CatBoost: Unbiased boosting with categorical features. *Proceedings of the 32nd International Conference on Neural Information Processing Systems, NIPS’18*, 6639–6649.

Rožanec, J. M., Fortuna, B., & Mladenić, D. (2022). Reframing Demand Forecasting: A Two-Fold Approach for Lumpy and Intermittent Demand. *Sustainability*, *14*(15), 9295. https://doi.org/10.3390/su14159295

Schuster, M., & Paliwal, K. K. (1997). Bidirectional recurrent neural networks. *IEEE Transactions on Signal Processing*, *45*(11), 2673–2681. https://doi.org/10.1109/78.650093

Seabold, S., & Perktold, J. (2010). *Statsmodels: Econometric and Statistical Modeling with Python*. 92–96. https://doi.org/10.25080/Majora-92bf1922-011

Smola, A. J., & Schölkopf, B. (2004). A tutorial on support vector regression. *Statistics and Computing*, *14*(3), 199–222. https://doi.org/10.1023/B:STCO.0000035301.49549.88

Smyl, S. (2020). A hybrid method of exponential smoothing and recurrent neural networks for time series forecasting. *International Journal of Forecasting*, *36*(1), 75–85. https://doi.org/10.1016/j.ijforecast.2019.03.017

Srivastava, N., Hinton, G., Krizhevsky, A., Sutskever, I., & Salakhutdinov, R. (2014). Dropout: A Simple Way to Prevent Neural Networks from Overfitting. *Journal of Machine Learning Research*, *15*(56), 1929–1958.

Strøm, E., & Gundersen, O. E. (2024). Performance metrics for multi-step forecasting measuring win-loss, seasonal variance and forecast stability: An empirical study. *Applied Intelligence*, *54*(21), 10490–10515. https://doi.org/10.1007/s10489-024-05715-4

Svetunkov, I., Kourentzes, N., & Killick, R. (2024). Multi-step estimators and shrinkage effect in time series models. *Computational Statistics*, *39*(3), 1203–1239. https://doi.org/10.1007/s00180-023-01377-x

Syntetos, A. A., Boylan, J. E., & Croston, J. D. (2005). On the categorization of demand patterns. *Journal of the Operational Research Society*, *56*(5), 495–503. https://doi.org/10.1057/palgrave.jors.2601841

Taieb, S. B., & Atiya, A. F. (2016). A Bias and Variance Analysis for Multistep-Ahead Time Series Forecasting. *IEEE Transactions on Neural Networks and Learning Systems*, *27*(1), 62–76. https://doi.org/10.1109/TNNLS.2015.2411629

Talagala, T. S., Li, F., & Kang, Y. (2022). FFORMPP: Feature-based forecast model performance prediction. *International Journal of Forecasting*, *38*(3), 920–943. https://doi.org/10.1016/j.ijforecast.2021.07.002

Tashman, L. J. (2000). Out-of-sample tests of forecasting accuracy: An analysis and review. *International Journal of Forecasting*, *16*(4), 437–450. https://doi.org/10.1016/S0169-2070(00)00065-0

Tibshirani, R. (1996). Regression Shrinkage and Selection Via the Lasso. *Journal of the Royal Statistical Society Series B: Statistical Methodology*, *58*(1), 267–288. https://doi.org/10.1111/j.2517-6161.1996.tb02080.x

Vaswani, A., Shazeer, N., Parmar, N., Uszkoreit, J., Jones, L., Gomez, A. N., Kaiser, Ł. ukasz, & Polosukhin, I. (2017). Attention is All you Need. In I. Guyon, U. V. Luxburg, S. Bengio, H. Wallach, R. Fergus, S. Vishwanathan, & R. Garnett (Eds.), *Advances in Neural Information Processing Systems* (Vol. 30). Curran Associates, Inc. https://proceedings.neurips.cc/paper_files/paper/2017/file/3f5ee243547dee91fbd053c1c4a845aa-Paper.pdf

Virtanen, P., Gommers, R., Oliphant, T. E., Haberland, M., Reddy, T., Cournapeau, D., Burovski, E., Peterson, P., Weckesser, W., Bright, J., Van Der Walt, S. J., Brett, M., Wilson, J., Millman, K. J., Mayorov, N., Nelson, A. R. J., Jones, E., Kern, R., Larson, E., … Vázquez-Baeza, Y. (2020). SciPy 1.0: Fundamental algorithms for scientific computing in Python. *Nature Methods*, *17*(3), 261–272. https://doi.org/10.1038/s41592-019-0686-2

Wang, X., Hyndman, R. J., Li, F., & Kang, Y. (2023). Forecast combinations: An over 50-year review. *International Journal of Forecasting*, *39*(4), 1518–1547. https://doi.org/10.1016/j.ijforecast.2022.11.005

Wang, Y., Wu, H., Dong, J., Qin, G., Zhang, H., Liu, Y., Qiu, Y., Wang, J., & Long, M. (2024). TimeXer: Empowering Transformers for Time Series Forecasting with Exogenous Variables. *Advances in Neural Information Processing Systems*, *37*, 469–498. https://doi.org/10.52202/079017-0015

Waskom, M. (2021). seaborn: Statistical data visualization. *Journal of Open Source Software*, *6*(60), 3021. https://doi.org/10.21105/joss.03021

Yasser, H. (2021). *Walmart Sales Prediction—(Best ML Algorithms)* [Data set]. Kaggle.

Yeon, S., Kim, J., Kim, H., Won, J., Kim, H., Sim, D., & Park, C. (2026). GARS: Gap-Aware Residual Selection for Long-Horizon Time-Series Forecasting. *Electronics*, *15*(18), 4137. https://doi.org/10.3390/electronics15184137

Zhang, R., Ma, X., Ding, W., & Zhan, J. (2023). MAP-FCRNN: Multi-step ahead prediction model using forecasting correction and RNN model with memory functions. *Information Sciences*, *646*, 119382. https://doi.org/10.1016/j.ins.2023.119382

Zou, H., & Hastie, T. (2005). Regularization and Variable Selection Via the Elastic Net. *Journal of the Royal Statistical Society Series B: Statistical Methodology*, *67*(2), 301–320. https://doi.org/10.1111/j.1467-9868.2005.00503.x